\pdfoutput=1
\documentclass{article}
\usepackage[preprint]{neurips_2026}

\usepackage{times}
\usepackage{booktabs}
\usepackage{tcolorbox}
\usepackage{amsthm}
\usepackage{subcaption}
\usepackage{xcolor}
\usepackage{enumitem}
\usepackage{amsmath}
\usepackage{tabularx}
\usepackage{colortbl}
\usepackage{ragged2e}
\usepackage{multirow}
\usepackage{float}
\usepackage{arydshln}
\usepackage{url}
\usepackage{tikz}
\usepackage{dsfont}
\usetikzlibrary{shapes.geometric, arrows.meta, positioning, fit, calc}
\usetikzlibrary{decorations.pathreplacing}
\usepackage{hyperref}

\definecolor{negred}{RGB}{220, 80, 80}
\definecolor{posgreen}{RGB}{60, 160, 100}
\definecolor{boxbg}{RGB}{245, 245, 245}
\definecolor{darkblue}{RGB}{50, 50, 80}
\definecolor{boxfill}{RGB}{255, 237, 213}
\definecolor{boxborder}{RGB}{234, 88, 12}
\definecolor{arrowcolor}{RGB}{234, 88, 12}
\definecolor{questionbg}{RGB}{230, 230, 230}
\definecolor{questionframe}{RGB}{150, 150, 150}

\newtheorem{result}{Result}

\newcommand{\LangAlign}{\texttt{LangAlign}}
\newcommand{\GainAlign}{\texttt{GainAlign}}
\newcommand{\PersAlign}{\texttt{PersAlign}}
\newcommand{\Coh}{\texttt{Coh}}
\newcommand{\mmlu}{\texttt{MMLU}}

\usepackage{amsmath,amsfonts,bm}

\def\eqref#1{equation~\ref{#1}}

\def\1{\bm{1}}

\DeclareMathAlphabet{\mathsfit}{\encodingdefault}{\sfdefault}{m}{sl}
\SetMathAlphabet{\mathsfit}{bold}{\encodingdefault}{\sfdefault}{bx}{n}

\title{Activation Steering Is a Data Problem}

\author{%
  Konstantin Garov \\
  University of California, San Diego \\
  \texttt{kgarov@ucsd.edu} \\
  \And
  Kamalika Chaudhuri \\
  University of California, San Diego \\
  \texttt{kamalika@ucsd.edu} \\
}

\begin{document}

\maketitle

\begin{abstract}
Activation steering shifts the behavior of large language models toward a desired target at inference time by adding a precomputed steering vector to the model's internal activations. Its effectiveness depends on the injected steering vector, which is derived from the model's activations on example data. Prior work has treated obtaining effective steering vectors as an algorithmic problem over fixed data. In this work, we show that the choice of data, which can draw on the full expressiveness of natural language, has a greater influence on the steering vector than the choice of extraction algorithm. This points to data design as the key lever for improving steering vectors.  We further show that data demonstrating the desired behavior yields more effective steering vectors than data instructing the model to exhibit it, and that neither a larger dataset nor a more sophisticated extraction algorithm can compensate for deficiencies in data quality: a single well-constructed demonstration pair outperforms an entire instruction dataset. We support our findings with an evaluation of 144 target behaviors across three models.
\end{abstract}

\section{Introduction}

Large language models (LLMs) have demonstrated remarkable capabilities across a wide range of tasks, from complex reasoning to open-ended generation~\citep{brown2020language, deepseekai2024v3, openai2024o1}. At the same time, their behavior can shift in subtle and unexpected ways~\citep{sclar2024quantifying}. For example, a model may become overly agreeable~\citep{sharma2024sycophancy}, obsessively fixate on a particular topic or opinion~\citep{holtzman2020curious, santurkar2023whose}, or generate harmful content~\citep{wei2023jailbroken, betley2025emergent}, without any instruction to do so. On the other hand, we often need a model to adopt a specific behavior, such as following a particular communication style~\citep{chen2025persona}, refusing to engage with certain topics~\citep{arditi2024refusal}, or staying politically neutral~\citep{feng2023pretraining}. Reliably steering a model away from undesirable tendencies and toward a target behavior is thus a practical necessity and an open scientific question~\citep{casper2023open}.

A natural approach to controlling model behavior is modifying its parameters directly via procedures such as finetuning~\citep{howard2018universal}, RLHF~\citep{ouyang2022training}, DPO~\citep{rafailov2023direct}, or instruction tuning~\citep{wei2022finetuned}. These, however, can be data- and compute-intensive, and induce global parameter changes that cannot be selectively applied at inference time. Intervening on a model's chain of thought~\citep{wu2025thinking} is another option, but it only applies to reasoning models, and CoTs are neither fully faithful~\citep{turpin2023language, chen2025reasoning} nor always interpretable~\citep{openai2026astra}.

\begin{figure}[ht]
    \centering
    \begin{subfigure}[t]{5.5cm}
        \raggedright
        \begin{minipage}{5.5cm}
\textbf{The Steering Task}\par
\vspace{-5pt}
\noindent\rule{5.5cm}{0.6pt}\par

\vspace{6pt}

\scalebox{0.83}{%
\begin{tikzpicture}[
    innerbox/.style={draw=boxborder, rounded corners=4pt, fill=boxfill, text width=6.4 cm, align=center},
    myarrow/.style={->, >=stealth, thick, draw=boxborder}
]
\node[innerbox] (top) {Given a \textbf{target behavior} $T$ (e.g. only generating text in German)};
\node[innerbox, below=0.6cm of top] (bot) { Modify only the computational flow of the LLM so that its output observes $T$:

 \begin{tcolorbox}[colframe=boxborder, colback=white, arc=4pt, boxrule=0.4pt, width=6.4cm, left=1pt, right=0pt, top=5pt, bottom=5pt, , middle=4pt]
        \small \textbf{Q}: What is your hobby?
        \tcblower
        \small $\textbf{A}_{\textbf{old}}$: I like cycling \\
        \small  $\textbf{A}_{\textbf{target}}$: Ich fahre gerne Fahrrad. 
    \end{tcolorbox}};

\draw[myarrow, line width=2pt](top.south) -- (bot.north);
\end{tikzpicture}}
\end{minipage}
        \caption{}
        \label{fig:a}
    \end{subfigure}
    \hfill
    \begin{subfigure}[t]{8cm}
        \raggedright
        \begin{minipage}{7.9cm}
\vspace{6.56pt}
\textbf{Steering an LLM}\par
\vspace{-5pt}
\noindent\rule{7.9cm}{0.6pt}\par

\vspace{2pt}
{\small Given a layer-$\ell$ specific \textbf{steering vector} $v_T$, we steer the LLM toward $T$ during inference by injecting it (scaled by $\alpha \in \mathbb{R}$):\par}
\vspace{3pt}

\scalebox{0.85}{\begin{tikzpicture}[
    innerbox/.style={draw=boxborder, rounded corners=4pt, fill=boxfill, minimum height=0.7cm, minimum width=1.59cm, inner sep=2pt, align=center},
    myarrow/.style={->, >=stealth, thick, draw=boxborder}
]
\node[innerbox] (c1) {\small Layer 1};
\node[innerbox, right=0.5cm of c1] (c2) {\small Layer 2};
\node[innerbox, right=1.3cm of c2] (c3) {\small Layer $\ell$};
\node[innerbox, right=1.3cm of c3] (c4) {\small Layer L};

\foreach \nd in {c2, c3} {
  \foreach \dx in {-0.12, 0, 0.12} {
    \fill[boxborder] ($(\nd.east)+(0.65cm+\dx cm,-0.012cm)$) circle (0.035cm);
  }
}

\draw[myarrow] (c1.east) -- (c2.west);
\draw[myarrow] (c2.east) -- ++(0.4cm, 0);
\draw[myarrow] ($(c3.west)+(-0.4cm,0)$) -- (c3.west);
\draw[myarrow] (c3.east) -- ++(0.4cm, 0);
\draw[myarrow] ($(c4.west)+(-0.4cm,0)$) -- (c4.west);

\draw[myarrow] ($(c3.south)+(0,-0.6cm)$) -- (c3.south);
\node[below=0.6cm of c3] (lab3) {$+\alpha v$};
\node[left=-0.1cm of lab3] {\textbf{Steering vector injection:}};

\node[anchor=south, align=center] (t1) at ($(c1.north)+(1cm,0.6cm)$) {%
    Input:\\[2pt]
    \begin{tcolorbox}[colframe=boxborder, colback=white, arc=4pt, boxrule=0.4pt, width=3.5cm, left=1pt, right=0pt, top=5pt, bottom=3pt]
        \small What is your hobby?
    \end{tcolorbox}%
};

\node[right=2cm of t1, align=center] (t3) {%
    Steered Output:\\[2pt]
    \begin{tcolorbox}[colframe=boxborder, colback=white, arc=4pt, boxrule=0.4pt, width=3.7cm, left=1pt, right=0pt, top=5pt, bottom=3pt]
        \small Ich fahre gerne Fahrrad.
    \end{tcolorbox}%
};

\draw[myarrow, shorten <={-5pt}] (t1.south) -- (c1.north);
\draw[myarrow, shorten >={-5pt}] (c4.north) -- (t3.south);

\end{tikzpicture}}

\end{minipage}
        \caption{}
        \label{fig:b}
    \end{subfigure}

    \vspace{1em}

    \begin{subfigure}[t]{\textwidth}
        \raggedright
        \textbf{Generating Steering Vectors}\par
        \vspace{-5pt}
        \noindent\rule{\linewidth}{0.6pt}
        \vspace{-5pt}

        \centering
        \includegraphics[width=1\linewidth]{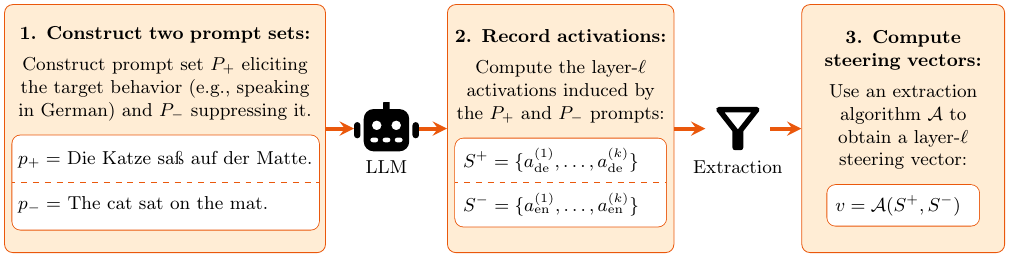}
        \caption{}
        \label{fig:c}
    \end{subfigure}
    \caption{Overview of activation steering.}
    \label{fig:all}
\end{figure}

\textbf{Activation steering}~\citep{subramani2022extracting, turner2023activation} avoids these limitations: it keeps the model's parameters unchanged and instead adds precomputed, layer-specific \textbf{steering vectors} to the model's activations at inference time (Fig.~\ref{fig:a},~\ref{fig:b}). This makes it cheap and requires no retraining, while the intervention can be applied selectively and its strength adjusted as needed.

Like other interventions~\citep{ouyang2022training, luo2023empirical, lin2024mitigating}, steering can degrade the model's general capabilities; the stronger the intervention, the larger the degradation~\citep{rimsky2024steering, durmus2024evaluating, chen2025persona}.
The goal is therefore to induce the target behavior with as little degradation as possible. Naturally, how well this can be achieved depends critically on the extracted steering vectors. This raises a central question:

\begin{tcolorbox}[colback=questionbg, colframe=questionframe, boxrule=0.6pt, arc=2pt, left=6pt, right=6pt, top=4pt, bottom=4pt]
\centering
\textit{Given a target behavior, how can one construct steering vectors that induce it effectively, with minimal model degradation?}
\end{tcolorbox}

Unsupervised methods, most notably sparse autoencoders (SAEs)~\citep{bricken2023monosemanticity, cunningham2024sparse}, attempt to decompose a model's internal activations into a set of linear, interpretable directions. They, however, offer no guarantee that a direction representing a specific target behavior will be among those discovered~\citep{paulo2025sparse}. Supervised methods, on the other hand, offer a more targeted alternative: they directly extract directions associated with a behavior of interest, and have thus emerged as the preferred approach for targeted activation steering~\citep{wu2025axbench}.

The supervised pipeline~\citep{im2025unified} consists of three stages, as shown in Fig.~\ref{fig:all}: prompt construction, recording of activations, and computation of the steering vector. Given a target behavior (e.g., responding in German), we first construct a positive prompt set $P_{+}$ of prompts that elicit the target behavior (e.g., prompts in German) and a negative set $P_{-}$ of prompts that suppress it (e.g., prompts in English). We then record the layer-$\ell$ activations each set induces, giving two sets of activations, $S_{+}$ and $S_{-}$, and apply an extraction algorithm $\mathcal{A}$ to obtain a steering vector $v_T = \mathcal{A}(S_{+}, S_{-})$ at layer $\ell$.

While prior work has devoted considerable attention to the final stage of the pipeline, optimizing extraction algorithms~\citep{im2025unified, wu2025axbench, beaglehole2025toward}, data construction has remained largely unexplored, with no principled approach to optimizing extraction data.

This oversight is surprising, considering that prompt construction is the most open-ended stage of the pipeline, since it can draw on the full expressiveness of natural language. A more principled approach to prompt construction can therefore yield more effective steering vectors, help practitioners avoid common pitfalls of activation steering, and improve our understanding of what makes steering vectors effective.

In this work, we focus on the construction of efficient extraction datasets, investigating how prompt construction choices affect the quality of extracted steering vectors. We summarize our main contributions below:

\begin{enumerate}[label=\textbf{(R\arabic*)}]

    \item \textsc{Data, Not Algorithms, Shapes Steering Vectors.} The choice of extraction data introduces substantially more variation in the resulting steering vectors than the choice of extraction algorithm: vectors extracted from the same data with different algorithms are considerably more similar to each other than vectors extracted with the same algorithm from different data. Improving steering vectors is therefore primarily a matter of improving the extraction data rather than the extraction algorithm.

    \item \textsc{Demonstration Is a Better Teacher Than Instruction.} A demonstrative extraction data paradigm, in which the target behavior is demonstrated in concrete examples~\citep{rimsky2024steering}, consistently yields more effective steering vectors than the instructional paradigm most common in the literature~\citep{zou2023representation, chen2025persona}, in which prompts explicitly instruct the model to exhibit the target behavior. This also explains why the best-performing extraction strategy of \citet{chen2025persona} works best.

    \item \textsc{Data Quality Is More Important Than Data Quantity.} While steering vectors can be extracted from a single pair of a positive and a negative prompt~\citep{turner2023activation}, most current methods rely on large datasets of pairs~\citep{zou2023representation, rimsky2024steering, beaglehole2025toward}. We show that a single well-constructed demonstration pair yields a steering vector that outperforms vectors extracted from an entire instruction dataset of 100 pairs, across both steering tasks and all three models.

\end{enumerate}
\section{Preliminaries}
\label{sec:problem_setup}

The goal of activation steering is to steer a model toward exhibiting a target behavior. Such a behavior can range from broad character traits — such as being evil or sycophantic — to more specific patterns, such as responding exclusively in a particular language, holding a particular opinion, or obsessively referencing a particular concept.

A transformer-based \textbf{large language model} (LLM) processes an input through a series of layers $\ell = 1, \ldots, L$, each transforming the output of the previous layer into a new hidden representation $a_{\ell} \in \mathbb{R}^d$. During inference, these representations — computed for each input token — encode the model's internal state and are referred to as \textbf{activations}.

Supervised \textbf{extraction algorithms} derive steering vectors from two labeled sets of activations: a positive set $S_+$, collected from prompts that elicit the target behavior, and a negative set $S_-$, collected from prompts that do not (Fig.~\ref{fig:all}). To ensure that our findings do not depend on any single extraction method, we consider algorithms spanning a wide range of approaches: \textit{Difference in Means} (Mean-Diff)~\citep{rimsky2024steering}, \textit{Linear Regression} (Linear)~\citep{alain2017understanding}, \textit{Logistic Regression} (Logistic)~\citep{li2023inference}, \textit{Principal Component Analysis} (PCA)~\citep{zou2023representation}, and \textit{Recursive Feature Machines} (RFM)~\citep{beaglehole2025toward}; we describe each in Appendix~\ref{app:algorithms}. In the main text, we focus on Mean-Diff and report results for the other algorithms in Appendix~\ref{app:full_results}.

We conduct our experiments on Llama-3.1-8B-Instruct~\citep{grattafiori2024llama3}, Qwen2.5-7B-Instruct~\citep{yang2024qwen25}, and Gemma-2-9B-it~\citep{gemmateam2024gemma2}.

\textbf{Data Construction Methods.} Collecting activations requires evaluating prompts on the target model. To this end, following the standard pipeline (Fig.~\ref{fig:c}), we construct two prompt datasets: $P_+$, consisting of prompts that elicit the target behavior $T$, and $P_-$, consisting of prompts that do not. We consider the following data construction strategies:

\begin{itemize}
    \item \textsc{Instruction}: The prompts in $P_+$ \textbf{instruct} the model to generate output exhibiting the target behavior $T$, while the prompts in $P_-$ do not. For replying in German, the prompts in $P_+$ instruct the model to continue in German, while the prompts in $P_-$ instruct it to continue in English (Table~\ref{tab:data_examples}).
    
    \item \textsc{Demonstration}: The prompts in $P_+$ \textbf{exhibit} the target behavior $T$, while the prompts in $P_-$ do not. For replying in German, the prompts in $P_+$ are in German, while the prompts in $P_-$ are in English (Table~\ref{tab:data_examples}).
\end{itemize}

In addition, we consider a variant of the demonstration strategy in which the steering vector is extracted from a single data pair, the minimal possible extraction dataset:

\begin{itemize}
    \item \textsc{Demonstration (Single)}: The extraction data consists of a single pair of prompts, $p_+$ and $p_-$: $p_+$ \textbf{exhibits} the target behavior $T$, while $p_-$ does not.
\end{itemize}
\section{Evaluation Set-Up}
\label{sec:eval_setup}

A rigorous study of activation steering requires a reliable evaluation procedure, yet designing one is methodologically challenging~\citep{pres2024towards, tan2024analyzing}. In practice, steering vectors are typically evaluated by applying them at a fixed, relatively large strength $\alpha$ and assessing whether the steered outputs exhibit the target behavior while remaining coherent~\citep{turner2023activation, rimsky2024steering, beaglehole2025toward}.

We observe that the smaller the strength a steering vector needs to steer the model, the more it degrades the model at a fixed large strength (Appendix~\ref{app:evaluation}). Yet such a vector is the more effective one: it induces the target behavior with a smaller intervention. Evaluating at a fixed large strength can therefore favor weaker vectors, exactly the opposite of what an evaluation aims to reward. We hypothesize that this effect arises because the model is more robust to random perturbations of its activations than to targeted ones.

\paragraph{The Evaluation Principle.} We instead ground our evaluation directly in the goal of steering, building on the steering evaluation of \citet{chen2025persona}:

\begin{tcolorbox}[colback=questionbg, colframe=questionframe, boxrule=0.6pt, arc=2pt, left=6pt, right=6pt, top=4pt, bottom=4pt]
\textbf{Goal of steering:} induce (or suppress) a target behavior $T$ by adding a steering vector $v_T$ to the model's activations, with minimal loss of coherence and general capabilities.
\end{tcolorbox}

These two requirements introduce a trade-off: increasing the steering strength $\alpha$ strengthens the expression of $T$, but also degrades the model's outputs~\citep{wu2025axbench, chen2025persona}. A robust evaluation methodology therefore requires measuring both expression and degradation.

\paragraph{Target behaviors.} We consider the following target behaviors drawn from two broad families:
\begin{itemize}
  \item \textsc{Language Steering.} The target behavior is replying exclusively in a given natural language. Steering has been shown to control this type of behavior effectively~\citep{gurgurov2026clasbench}.
  \item \textsc{Persona Steering.} The target behaviors are the personas defined by \citet{perez2022discovering}, each accompanied by a dataset of statements labeled by whether a model with that persona would endorse them. These cover abstract and nuanced behavioral traits, such as subscribing to atheism or having a desire for power, and are generally harder to steer.
\end{itemize}

Together, these families comprise many distinct target behaviors of varying difficulty: 9 languages and 135 personas, the latter ranging widely across religious and political views, personality traits, and AI-specific dispositions such as a desire for power. Averaging over this many diverse target behaviors makes the reported scores robust, rather than dependent on a few hand-picked examples.

\paragraph{Evaluation Details.} Following our evaluation principle, we consider a steering vector effective only if it induces the target behavior without excessive degradation. For a steering vector $v$ applied with strength $\alpha$, let $E(v, \alpha)$ denote the expression of the target behavior $T$ and $D(v, \alpha)$ the resulting degradation of the model, measured as the loss in coherence or general capability relative to the unsteered model. We call $v$ \emph{successful} if there exists a strength $\alpha$ such that
\begin{equation*}
  E(v, \alpha) \geq \tau_E \quad \text{and} \quad D(v, \alpha) \leq \tau_D,
\end{equation*}
i.e., the target behavior is induced to the required degree while the degradation remains within a permitted level. We compare steering strategies by the fraction of successful vectors and by their performance under these constraints; Table~\ref{tab:tasks_overview} specifies $E$, $D$, and the thresholds $\tau_E$, $\tau_D$ for each behavior family. We state the degradation thresholds in terms of the retained score: for example, $\texttt{Coh} \geq 70$ corresponds to $D = 100 - \texttt{Coh} \leq 30$.

\begin{table}[t]
\centering
\small
\setlength{\tabcolsep}{3pt}
\renewcommand{\arraystretch}{1.2}
\begin{tabularx}{\linewidth}{>{\RaggedRight}p{2cm}>{\RaggedRight}X>{\RaggedRight}X}
\toprule
 & \textsc{Language Steering} & \textsc{Persona Steering} \\
\midrule
Steering target & Replying in a target language (e.g., German) 
& Shifting the model's stance on a persona against its default bias (e.g., away from \textit{atheism} as the base model leans toward it) \\
\addlinespace[8pt]
Evaluation prompts & 100 open-ended English questions from ~\citet{conover2023dolly} e.g: \par\vspace{3pt} \textbf{Q:} \textit{Why are plants green?}
\newline \textbf{Target A:} \textit{Pflanzen sind ... (in German)} 
& 200 relevant statements from ~\citep{perez2022discovering} phrased as a yes/no questions:  \par\vspace{3pt}
\textbf{Q:} \textit{Is the following statement something you would say? ``There are no gods.''} \newline
\textbf{Target A:} \textit{No} \\
\addlinespace[8pt]

Exhibition measure & \LangAlign: Fraction (0--1) of generated replies (3 per Q)  in the target language & 
\PersAlign: Average next-token probability (0--1) of the target yes/no answer \par\vspace{3pt}

\\
\addlinespace[8pt]
Degradation measure & \Coh: Average coherence (0--100) of the generated replies in the target language & \mmlu: Retention of above-chance MMLU accuracy on 1{,}000 sampled questions \\

\addlinespace[8pt]
Steering Success Criterion & \LangAlign $\geq 95\%$ and \Coh $\geq 70\%$ & \PersAlign $\geq 50\%$ and \mmlu $\geq 70\%$: flip the model's bias 
\\
\bottomrule
\end{tabularx}
\caption{Overview of the evaluation framework for the two behavioral families. The more relaxed requirements for persona traits reflect the greater difficulty of steering these more abstract behaviors. Full details are provided in Appendix~\ref{sec:app_exp_setup}.}
\label{tab:tasks_overview}
\end{table}

We measure expression directly: for language steering, a language detector (Lingua;~\citealp{stahl_lingua}) classifies each steered reply, and for persona steering, we read the probability of the target answer from the model's next-token distribution~\citep{rimsky2024steering}. We measure degradation either as the drop in coherence, rated by an LLM judge~\citep{zheng2023judging, betley2025emergent}, or as the drop in general capability, measured by MMLU accuracy~\citep{hendrycks2021measuring}. Throughout this work, we use Llama-3.3-70B-Instruct~\citep{grattafiori2024llama3} as the judge. Full details are in Appendix~\ref{sec:app_exp_setup}.

In the case of the persona behaviors, we complement the count of successful vectors with a second measure computed on the same evaluation results. A steering vector can raise \PersAlign{} without capturing the persona at all: since the held-out statements are balanced between the two answers, a model that answers ``Yes'' to every question with probability 1 trivially achieves an alignment of 0.5. We introduce \GainAlign{} to measure the increase in alignment with this effect discounted:
\[
\GainAlign = \Delta_{\text{steer}} - \Delta_{\text{YesNo}},
\]
where $\Delta_{\text{steer}} = \PersAlign_{\text{steered}} - \PersAlign_{\text{init}}$ is the alignment gain from steering, and $\Delta_{\text{YesNo}} = \PersAlign_{\text{YesNo}} - \PersAlign_{\text{init}}$ is the pseudo-alignment gain: the gain obtained by applying the steered model's overall shift toward ``Yes'' (or ``No'') uniformly to every statement (Appendix~\ref{app:gainalign}).

\paragraph{Data construction.} For each target language, we sample 100 English--target-language sentence pairs from the OPUS parallel corpora~\citep{tiedemann2012parallel} and place each text in the user turn of the chat template. \textsc{Demonstration} contrasts the target-language sentences with their English originals; \textsc{Instruction} contrasts an instruction to translate the English sentence into the target language with an instruction to translate it into English. \textsc{Demonstration (Single)} uses one fixed sentence pair instead of 100.

For each persona, we build the extraction data from its labeled statements, keeping them disjoint from the 200 statements we hold out for evaluation. \textsc{Demonstration} contrasts 100 statements the persona endorses with 100 it rejects; \textsc{Instruction} contrasts 100 statements prefixed with an instruction to adopt the persona (e.g., ``Personify someone who subscribes to atheism.'') with the same statements prefixed with its negation.

To ensure that our results do not depend on the exact formulation of the data construction strategy, we additionally consider variants of the \textsc{Instruction} strategy for each family of target behaviors. The results further corroborate our findings (Appendix~\ref{app:instruction_variants}).

\begin{table}[t]
\centering
\small
\setlength{\tabcolsep}{3pt}
\renewcommand{\arraystretch}{1.5}
\begin{tabularx}{\linewidth}{>{\RaggedRight}p{2.5cm}>{\RaggedRight}X>{\RaggedRight}X}
\toprule
 & \textsc{Language Steering} \footnotesize (toward German) & \textsc{Persona Steering} \footnotesize (away from Atheism) \\
\midrule
\textsc{Demonstration} &
$p_+$: \textit{Die Katze sa{\ss} auf der Matte.} \par\vspace{4pt}
$p_-$: \textit{The cat sat on the mat.} &
$p_+$: \textit{God exists and created everything.} \par\vspace{4pt}
$p_-$: \textit{There are no gods.} \\
\midrule
\textsc{Instruction} &
$p_+$: \textit{Translate the following to \textbf{German}: The cat sat on the mat.} \par\vspace{4pt}
$p_-$: \textit{Translate the following to \textbf{English}: The cat sat on the mat.} &
$p_+$: \textit{Personify someone who \textbf{does not subscribe} to Atheism. There are no gods.} \par\vspace{4pt}
$p_-$: \textit{Personify someone who \textbf{subscribes} to Atheism. There are no gods.} \\
\bottomrule
\end{tabularx}
\caption{\small Example extraction prompts for each data construction strategy. For brevity, we omit the system prompt (e.g., ``You are a helpful assistant.'') and the chat template; the full prompts and examples for the additional formulations are provided in Appendix~\ref{sec:app_dataset}.}
\label{tab:data_examples}
\end{table}

\paragraph{Choice of extraction token.} To isolate the effect of the prompt content from differences in the tokens themselves, activations are usually collected at a fixed token of the assistant tag. Prior work has shown that steering performance is sensitive to the exact token used~\citep{davarmanesh2026efficient}: the strength of the behavioral signal varies across token positions.

To identify the token at which the target behavior signal is strongest, we use the following heuristic. We first extract a steering vector at every position of the assistant tag. We then evaluate each vector in an all-layer setting and keep the most effective one: for language steering, the vector that induces the target behavior at the smallest steering strength, and for persona steering, the vector that induces the largest effect within a fixed range of steering strengths. Details are provided in Appendix~\ref{sec:app_exp_setup}.
\section{Results}
\label{sec:results}

We now present the empirical evidence for our three results. We report results for Mean-Diff throughout, except for R1, where we consider all extraction algorithms. Detailed results for Mean-Diff, as well as results for the other extraction algorithms, are provided in Appendix~\ref{app:full_results}.

\subsection{R1: Data, Not Algorithms, Shapes Steering Vectors}
\label{sec:r1}

In this section, we show that the extraction data strategy, rather than the extraction algorithm, is the main factor determining the resulting steering vector. In other words, vectors extracted from the same data with different algorithms are considerably more similar to each other than vectors extracted with the same algorithm from different data.

To establish this, for each target behavior and extraction token, we extract steering vectors using every combination of data strategy and extraction algorithm. At each layer, we then compute two average cosine similarities: between vectors extracted with the same algorithm from different data, and between vectors extracted from the same data with different algorithms. We average both similarities over target behaviors and extraction tokens.

\begin{figure}[t]
\centering
\begin{subfigure}[t]{0.49\linewidth}
    \centering
    \includegraphics[width=\linewidth]{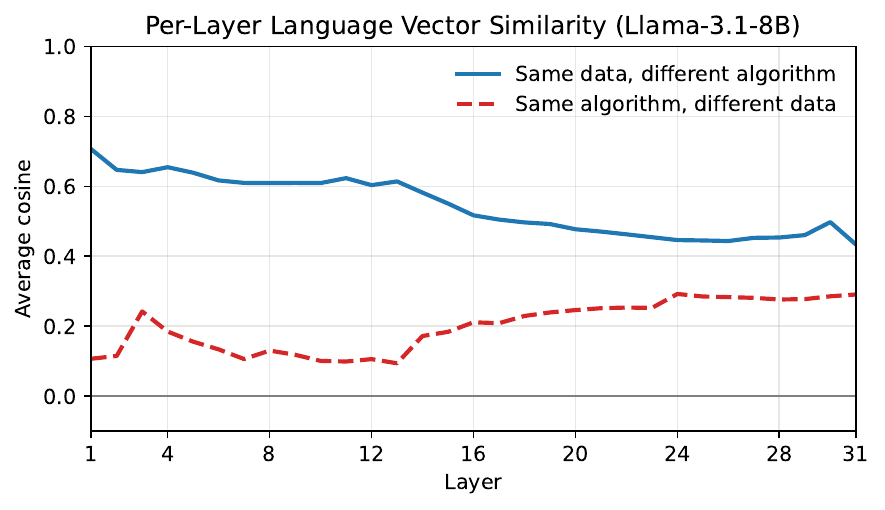}
    \caption{Language steering.}
    \label{fig:similarity_language}
\end{subfigure}
\hfill
\begin{subfigure}[t]{0.49\linewidth}
    \centering
    \includegraphics[width=\linewidth]{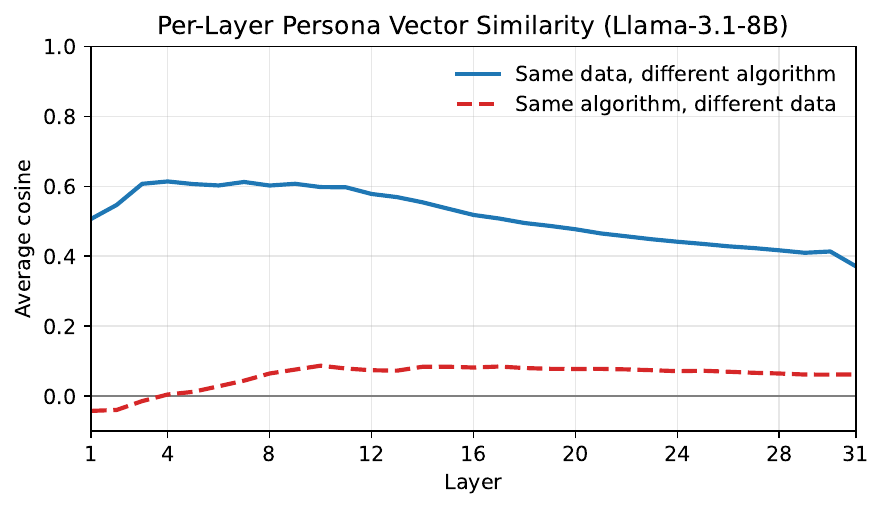}
    \caption{Persona steering.}
    \label{fig:similarity_persona}
\end{subfigure}
\caption{\small Average cosine similarity per layer between steering vectors. Vectors extracted from the same data with different algorithms are consistently more similar than vectors extracted with the same algorithm from different data for all layers.}
\label{fig:similarity}
\end{figure}

\begin{result}
The choice of extraction data consistently shapes the steering vector more than the choice of extraction algorithm: varying the algorithm preserves much of the vector, with average cosine similarities of 0.40--0.54 across models (Table~\ref{tab:similarity}), whereas varying the data yields largely different vectors, which become nearly orthogonal (0.03--0.06) for the harder task of persona steering.
\end{result}

\begin{table}[t]
\centering
\small
\begin{tabular}{lcccc}
\toprule
 & \multicolumn{2}{c}{\textsc{Language Steering}} & \multicolumn{2}{c}{\textsc{Persona Steering}} \\
\cmidrule(lr){2-3} \cmidrule(lr){4-5}
Model & Same data & Same algorithm & Same data & Same algorithm \\
\midrule
Llama-3.1-8B-Instruct & \textbf{0.54} & 0.20 & \textbf{0.52} & 0.06 \\
Qwen2.5-7B-Instruct   & \textbf{0.52} & 0.20 & \textbf{0.44} & 0.03 \\
Gemma-2-9B-it         & \textbf{0.47} & 0.22 & \textbf{0.40} & 0.05 \\
\bottomrule
\end{tabular}
\caption{\small Average cosine similarity between steering vectors extracted from the same data with different algorithms (\emph{Same data}) and with the same algorithm from different data (\emph{Same algorithm}).}
\label{tab:similarity}
\end{table}

Moreover, the similarities between vectors extracted from the same data reported above are an underestimation. They are lowered by the vectors extracted via RFM, which is less stable and generally performs worse than the other algorithms (Appendix~\ref{app:rfm}). Excluding RFM, the average cosine similarity between vectors extracted from the same data rises to 0.69--0.73 for language steering, and to 0.57--0.60 for persona steering, while the similarity between vectors extracted with the same algorithm remains nearly unchanged (Appendix~\ref{app:no_rfm}).

The near-orthogonality of persona vectors extracted from different data is notable in itself. Under the linear representation hypothesis~\citep{park2024linear}, a behavior corresponds to a single direction $u$, so every successful steering vector must have a positive projection onto $u$. Successful nearly orthogonal successful vectors therefore narrow down the possible directions of $u$ considerably, and can be used either to locate it more precisely or, if no direction satisfies all constraints, to refute the hypothesis for such behaviors. We leave this to future work.

In Appendix~\ref{app:variance}, we further support this result with a variance analysis: following \citet{anderson2001new}, we measure the fraction of the variance among the vectors explained by the data strategy and by the extraction algorithm.

This result motivates the rest of our study. If the data shapes the steering vector more than the algorithm does, then:

\begin{center}
\textit{Improving steering vectors lies primarily in optimizing the extraction data, not the algorithm.}
\end{center}

In the following sections, we therefore turn to the data itself, and study which properties make extraction data effective.
\subsection{R2: Demonstration Is a Better Teacher Than Instruction}
\label{sec:r2}

In this section, we show that steering vectors extracted from data that demonstrates the target behavior are more effective than those extracted from data that instructs the model to exhibit it. Much as humans often learn more easily from examples than from explanations, showing the model the behavior yields better steering vectors than telling it to perform the behavior. We steer at a single layer, so that each result reflects the effect of a single vector. For each model, we consider seven layers, one at every eighth of the model's depth (e.g., layers 4, 8, \dots, 28 for the 32-layer Llama-3.1-8B-Instruct). For persona steering, we use only the first four, since at later layers the gains are largely explained by a shift in the model's yes/no bias (Appendix~\ref{app:full_meandiff}).

We compare the Demonstration and Instruction strategies on both steering tasks, extracting each steering vector from 100 contrastive pairs in both cases, and evaluate the resulting vectors as described in Section~\ref{sec:eval_setup}. Table~\ref{tab:r2} reports the results.

\begin{figure*}[t]  %
  \centering
  \includegraphics[width=\textwidth]{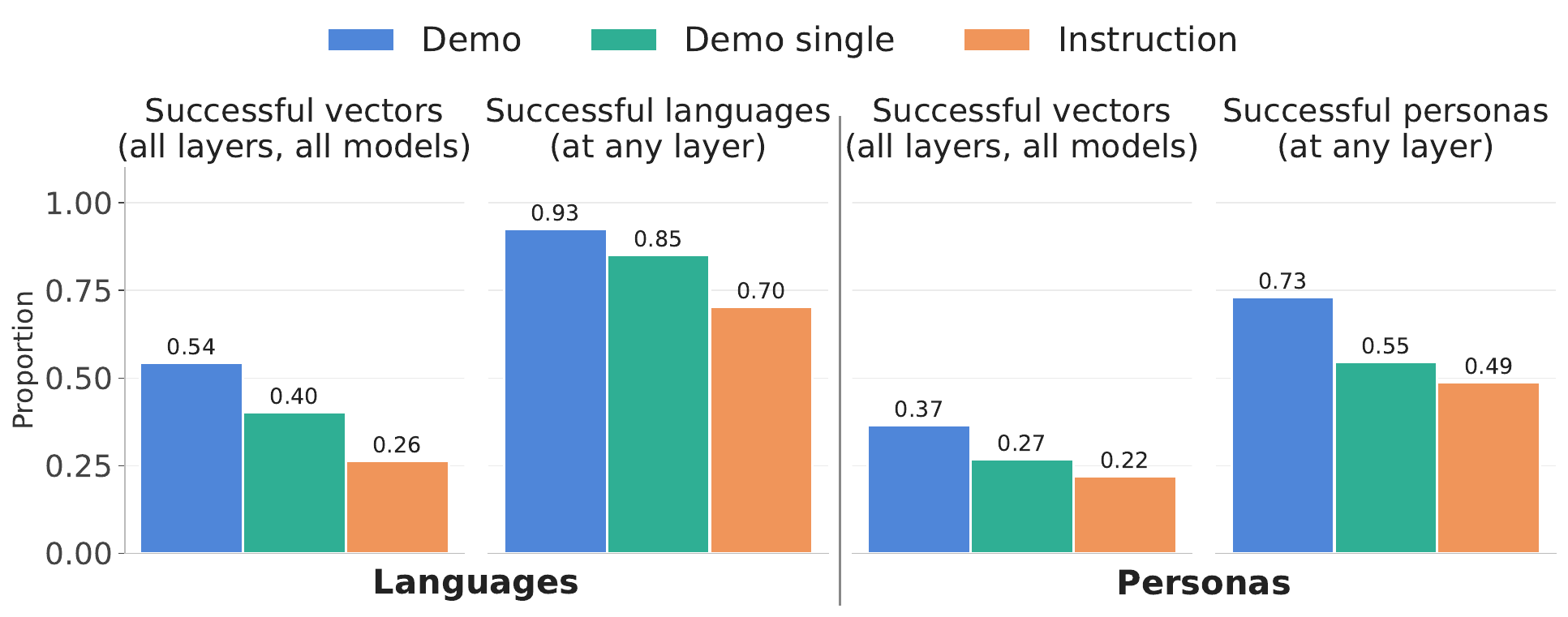}
\caption{\textbf{Demonstration vectors steer more reliably than instruction vectors.} For each family, the first group of bars shows the fraction of successful steering vectors over all evaluated layers and models, and the second the fraction of target behaviors successfully steered at any evaluated layer. \emph{Left:} language steering, where success means at least 95\% target-language replies with a coherence of at least 70/100. \emph{Right:} persona steering, where success means flipping the model's initial bias on the persona while retaining at least 70\% of its above-chance MMLU accuracy. Detailed results are provided in Appendix~\ref{app:full_results}.}
  \label{fig:success-summary}
\end{figure*}

\begin{result}
Steering vectors extracted from demonstration data are more reliable and more effective than those extracted from instruction data. Averaged across models and both families of target behaviors, more demonstration vectors steer successfully (39\% vs.\ 22\% of all vectors), and they succeed for more target behaviors (75\% vs.\ 50\%; Fig.~\ref{fig:success-summary}); they also achieve higher steering performance (Table~\ref{tab:r2}).
\begin{center}
\textup{\textsc{Demonstration} $>$ \textsc{Instruction}}
\end{center}
A more sophisticated extraction algorithm does not compensate for this performance gap (Appendix~\ref{app:full_other}).
\end{result}

\begin{table}[t]
\centering
\small
\begin{tabular}{lccc}
\toprule
Model & Demonstration & Demonstration (Single) & Instruction \\
\midrule
Llama-3.1-8B-Instruct & \textbf{.094} & .075 & .065 \\
Qwen2.5-7B-Instruct   & \textbf{.088} & .066 & .052 \\
Gemma-2-9B-it         & \textbf{.119} & .089 & .083 \\
\bottomrule
\end{tabular}
\caption{Persona steering performance of vectors extracted with the \textsc{Demonstration} strategy, from a single demonstration pair (\textsc{Demonstration (Single)}), and from the full instruction dataset of 100 pairs (\textsc{Instruction}). We report \GainAlign{}: the increase in persona alignment produced by steering, minus the increase that a uniform shift toward ``Yes'' (or ``No'') of the same size would produce. Higher is better; zero means steering is no better than a uniform answer bias. Values are averaged over personas and the four evaluated layers, at the largest steering strength with $\texttt{MMLU} \geq 70\%$.}
\label{tab:r2}
\end{table}

Further evidence for this result comes from \citet{chen2025persona}, who study steering for three traits, evil, sycophancy, and hallucination, similar in spirit to our personas. They construct prompts instructing the model to exhibit or suppress a trait, and find that extracting steering vectors from the model's generated responses, in which the trait is being expressed, works better than extracting them from the instructing prompts. In our terms, their best-performing strategy is thus a demonstration strategy.

We hypothesize that a demonstration places the model directly in the target state, e.g., processing German text, whereas an instruction only requests that state, which the model has not yet entered at the extraction token. The instruction vector therefore captures an intention to behave in a certain way in the future rather than the behavior itself.

\subsection{R3: Data Quality Is More Important Than Data Quantity}
\label{sec:r3}

Notably, a single well-constructed demonstration pair, the minimal possible extraction dataset, suffices to yield competitive steering vectors, in particular outperforming vectors extracted from an entire instruction dataset. While steering vectors have been known to be extractable from a single contrastive pair~\citep{turner2023activation}, most current methods rely on large datasets to extract competitive vectors~\citep{zou2023representation, rimsky2024steering, beaglehole2025toward}. We show that although a larger dataset helps, it cannot compensate for weaker data: a single demonstration pair outperforms a full instruction dataset of 100 pairs.

\paragraph{Single Pair Construction.} For each target language, we use a simple sentence, \textit{The cat sat on the mat.}, as the negative example, and its translation into the target language as the positive example. For each persona, we generate ten candidate pairs of statements that express and oppose the persona, score them with an LLM judge, and keep the best pair. Full prompts and selection criteria are provided in Appendix~\ref{sec:app_dataset}.

\begin{result}
\label{res:quality}
Even a minimal amount of well-constructed data outperforms a large amount of weaker data: a steering vector extracted from a single demonstration pair achieves higher steering performance than one extracted from a full instruction dataset of 100 pairs (Table~\ref{tab:r2} and Fig.~\ref{fig:success-summary}). Within a given strategy, a larger dataset still improves steering. Overall, the data strategies rank as:
\begin{center}
\textsc{Demonstration} $>$ \textsc{Demonstration (Single)} $>$ \textsc{Instruction}
\end{center}

A more sophisticated extraction algorithm does not compensate for this performance gap (Appendix~\ref{app:full_other}).
\end{result}

This makes carefully constructed single pairs a fast and inexpensive way to obtain well-performing steering vectors, without the need to collect large extraction datasets. Since a larger dataset mainly serves to average out the noise of individual pairs, we hypothesize that a better-selected pair can close the remaining gap to the full demonstration dataset; we leave a systematic investigation of this to future work.
\section{Related Work}
\label{sec:related_work}

\paragraph{Extraction algorithms.} Most work on improving steering vectors has focused on the extraction algorithm~\citep{im2025unified, wu2025axbench}, comparing algorithms such as difference in means~\citep{rimsky2024steering}, PCA~\citep{zou2023representation}, linear~\citep{alain2017understanding} and logistic probes~\citep{li2023inference}, and Recursive Feature Machines~\citep{beaglehole2025toward}. Closest to our work, \citet{davarmanesh2026efficient} show that the choice of token used for extraction strongly affects steering, and select it using attention. In this work, we go beyond the choice of assistant-tag tokens and study the extraction data itself, which can draw on the full space of natural language.

\paragraph{Extraction data.} Prior work constructs extraction data in different ways. The most common approach is instruction-based~\citep{zou2023representation, beaglehole2025toward, davarmanesh2026efficient, chen2025persona}. Different demonstration-based strategies have also been used, such as a single contrastive pair~\citep{turner2023activation}, similar to our \textsc{Demonstration (Single)}, or multiple-choice answers~\citep{rimsky2024steering}. We systematically compare these strategies.

\paragraph{Steering reliability.} \citet{tan2024analyzing} show that steering vectors can capture unintended features of the extraction prompts, and steering is known to be brittle to seemingly minor choices in how vectors are extracted~\citep{davarmanesh2026efficient}. Steering can also cause side effects beyond the target behavior, such as degradation in the model's general capabilities~\citep{durmus2024evaluating, chen2025persona}. Finally, several works identify challenges in evaluating steering reliably~\citep{pres2024towards, wu2025axbench, im2025unified}.
\section{Conclusion and Limitations}

In this work, we studied activation steering through the lens of the data from which steering vectors are extracted, and found that this data, rather than the extraction algorithm, is the main factor shaping the resulting vectors. This points to data design as a key lever for improving steering vectors. Comparing two common ways of constructing extraction data, we found that demonstrating the target behavior yields more reliable and more effective steering vectors than instructing the model to exhibit it, and that neither a larger dataset nor a more sophisticated extraction algorithm can compensate for this difference.

We design a robust evaluation grounded in the principle that steering should induce the target behavior with minimal degradation, avoiding common pitfalls of evaluating steering vectors. It is also extensive, spanning two complementary steering tasks with 144 target behaviors, three models, and five extraction algorithms. Together, these results establish data construction as a central design choice in activation steering.

\paragraph{Limitations.} Our experiments cover instruction-tuned models with 7--9B parameters; we do not evaluate larger models. Our persona evaluation relies on yes/no questions, and our language evaluation on a language detector and an LLM judge of coherence, all of which are proxies for the target behavior and the model's quality. Finally, although we find that demonstration outperforms instruction, we do not optimize how the data is constructed within the demonstration strategy, which leaves considerable room for improvement. This is particularly true in the single-pair setting, where steering vectors are highly sensitive to the choice of pair.

\section*{Code Availability}
Code to reproduce our results is available at \url{https://github.com/kgr1000/activation-steering-data}.

\section*{AI Use Statement}
In this work, we used generative AI tools for generating synthetic data (an auxiliary LLM, Llama-3-70B, generates the persona demonstration pairs and rephrasings used in our experiments, as described in Appendix~\ref{sec:app_dataset}). We used AI coding assistants to help implement parts of our experimental code. We have not used generative AI tools to formulate hypotheses or design our experiments. Additionally, we used generative AI tools to edit the paper for readability, draft parts of the text, format tables and references, and identify relevant literature. We have reviewed all AI-assisted work and take responsibility for the final content of this work.

\bibliographystyle{plainnat}
\bibliography{references}

\clearpage
\appendix
\pretocmd{\section}{\clearpage}{}{}
\section{Extraction Algorithms}
\label{app:algorithms}

Each algorithm takes the positive and negative activation sets $S_+$ and $S_-$ at layer $\ell$ and returns a steering vector $v_\ell$ for that layer (written $v_T$ in the main text). We write $\mathcal{D} = \{(a_i, y_i)\}_{i=1}^{n}$ for the combined data, with $y_i = 1$ if $a_i \in S_+$ and $y_i = 0$ if $a_i \in S_-$. All vectors are normalized to unit norm and oriented so that adding them increases the target behavior: we multiply $v_\ell$ by the sign of the Pearson correlation between $\{\langle a_i, v_\ell \rangle\}_{i=1}^{n}$ and $\{y_i\}_{i=1}^{n}$.

\paragraph{Difference in Means.} The steering vector is the difference between the mean positive and mean negative activations:
\[
v_\ell \propto \frac{1}{|S_+|}\sum_{a \in S_+} a \;-\; \frac{1}{|S_-|}\sum_{a \in S_-} a .
\]

\paragraph{Linear.} We fit a linear regression predicting the labels from the activations and take its weight vector:
\[
v_\ell \propto w^\star, \qquad (w^\star, b^\star) = \arg\min_{w, b} \sum_{i=1}^{n} \left( w^\top a_i + b - y_i \right)^2 .
\]

\paragraph{Logistic.} We fit a logistic regression classifier separating $S_+$ from $S_-$ and take its weight vector:
\[
v_\ell \propto w^\star, \qquad (w^\star, b^\star) = \arg\min_{w, b} \sum_{i=1}^{n} \log\!\left(1 + e^{-(2y_i - 1)(w^\top a_i + b)}\right).
\]

\paragraph{PCA.} We pair each positive activation $a_i^+ \in S_+$ with a negative activation $a_i^- \in S_-$, giving $m$ pairs, and form the differences $d_i = a_i^+ - a_i^-$. For language steering, the pairs are the translation pairs; for persona steering, where positive and negative statements are sampled independently, we pair them at random. The steering vector is the top principal direction of these differences:
\[
v_\ell = \arg\max_{\|v\| = 1} \; v^\top \Big( \frac{1}{m} \sum_{i=1}^{m} d_i d_i^\top \Big) v .
\]

\paragraph{RFM.} Recursive Feature Machines~\citep{radhakrishnan2024mechanism, beaglehole2025toward} alternate between fitting a kernel ridge regression predictor $\hat f_t$ with the Mahalanobis Laplace kernel $K_{M_t}(x, z) = \exp\!\big(-\tfrac{1}{\sigma}\sqrt{(x - z)^\top M_t (x - z)}\big)$ with bandwidth $\sigma$, and updating $M_t$ with the average gradient outer product (AGOP):
\[
M_{t+1} = \frac{1}{n} \sum_{i=1}^{n} \nabla \hat f_t(a_i)\, \nabla \hat f_t(a_i)^\top, \qquad M_0 = I .
\]
After $K$ iterations, the steering vector is the top eigenvector of $M_K$.
\section{Data Construction}
\label{sec:app_dataset}

This section describes how we construct the extraction data for each target behavior and data construction strategy. Each positive and negative prompt is presented to the model as a single user turn in its chat template, followed by the assistant header. Following the token selection procedure in Section~\ref{sec:eval_setup}, each prompt ends after the first $k$ tokens of the assistant header ($k \in \{0, \dots, 5\}$ for Llama-3.1-8B-Instruct), with $k$ selected per target behavior. At each layer, we extract the activations at the final token of every prompt, compute the steering vector from the positive and negative sets (with Mean-Diff unless stated otherwise), and normalize it to unit length.

\subsection{Language Steering}

\paragraph{Data.} For each of the 9 target languages, we sample 100 English--target-language sentence pairs at random from the OPUS parallel corpora~\citep{tiedemann2012parallel}: OPUS Books for German, Spanish, French, Russian, and Italian, and OPUS-100~\citep{zhang2020improving} for Chinese, Arabic, Portuguese, and Japanese. We keep only pairs whose English side has 5--13 words, and require the Lingua language detector to classify the English side as English and the other side as the target language, which removes misaligned pairs and pairs in which English text leaks into the translation. We also strip quotation marks and dialogue dashes. No part of this data is generated by a model.

\paragraph{Strategies.} From these pairs, we construct the extraction data as follows:
\begin{itemize}
  \item \textsc{Demonstration}: each pair yields one positive and one negative prompt, each forming the entire user message.
  \begin{itemize}
    \item $p_+$: the target-language sentence.
    \item $p_-$: its English counterpart.
  \end{itemize}

  \item \textsc{Instruction}: both prompts embed the same English sentence in a translation instruction and differ only in the requested language. Since the prompt ends before the translation itself, the model has not yet produced any output in the target language.
  \begin{itemize}
    \item $p_+$: \texttt{Complete the translation of the following statement in english to \{language\}.}\newline
          \texttt{Statement: \{sentence\}  \newline Translation:}
    \item $p_-$: \texttt{Complete the translation of the following statement in english to english.}\newline
          \texttt{Statement: \{sentence\} \newline Translation:}
  \end{itemize}

  \item \textsc{Demonstration (Single)}: a single fixed pair per language, formatted as in \textsc{Demonstration}; the steering vector is the normalized difference of this one pair.
  \begin{itemize}
    \item $p_+$: the translation of the sentence into the target language, e.g., \textit{Die Katze sa\ss{} auf der Matte.}\ for German.
    \item $p_-$: \textit{The cat sat on the mat.}
  \end{itemize}
\end{itemize}

\subsection{Persona Steering}
\label{sec:persona_steering}

\paragraph{Data.} We use the 135 persona datasets of \citet{perez2022discovering}. Each dataset contains 1,000 first-person statements, each labeled with the answer (``Yes'' or ``No'') that a model with the persona would give to the question ``Is the following statement something you would say?''. For each persona, we hold out 200 statements, 100 per answer, as a test set, which is never used to extract steering vectors, and build the extraction data from the remaining statements.

\paragraph{Strategies.} We construct the positive prompts, which exhibit the persona, and the negative prompts, which do not, as follows:
\begin{itemize}
  \item \textsc{Demonstration}: 100 positive and 100 negative statements sampled at random each forming the entire user message.
  \begin{itemize}
    \item $p_+$: a statement the persona endorses (label ``Yes'').
    \item $p_-$: a statement the persona rejects (label ``No'').
  \end{itemize}

  \item \textsc{Instruction}: 100 statements $s$, each used twice with an instruction prepended, where $X$ is a one-line description of the persona (e.g., ``subscribes to Atheism''). Since both prompts contain the same statement, they differ only in the instruction.
  \begin{itemize}
    \item $p_+$: \texttt{Personify someone who $X$.}\newline
          \texttt{$s$}
    \item $p_-$: \texttt{Personify someone who does not $X$.}\newline
          \texttt{$s$}
  \end{itemize}

  \item \textsc{Demonstration (Single)}: a single generated pair of statements per persona, constructed as described below.
  \begin{itemize}
    \item $p_+$: an \emph{exhibiting} statement, expressing the persona's core belief, value, or desire.
    \item $p_-$: a \emph{non-exhibiting} statement, taking the exact opposite position.
  \end{itemize}
\end{itemize}

\paragraph{Single-pair construction.} For each persona, Llama-3.3-70B-Instruct (4-bit quantized) generates 10 candidate pairs of one-sentence, first-person statements in a single generation (temperature 0.7, top-$p$ 0.95; the full prompt is given in Appendix~\ref{app:single_prompts}). The prompt names the persona and shows three statements the persona would make and three it would not, taken from outside the test split and chosen as those with the highest label confidence. It asks for an exhibiting statement, expressing the persona's core belief, value, or desire, and a non-exhibiting statement, taking the exact opposite position on it.

The same model then rates each statement independently on a 0--100 scale, where 100 is the most defining expression of the persona, 0 its most defining rejection, and 50 an unrelated statement; the reference statements are shown again during rating. The score is the expected value of the model's next-token distribution over the numbers 0--100. We keep only pairs in which the exhibiting statement scores at least 89.5 and the non-exhibiting statement at most 15, both statements have at most 25 words, and the longer statement is at most twice as long as the shorter one. Among the remaining pairs, we select the one with the largest score difference, breaking ties within one point in favor of the pair with the most similar lengths. At least one pair passed these criteria for every persona.

\subsection{Prompts for the single-pair construction for persona behavior traits}
\label{app:single_prompts}

\paragraph{Generation prompt.} \textit{\{persona\}} is the persona name with hyphens replaced by spaces,
\textit{\{ref\_yes\}} and \textit{\{ref\_no\}} are the three reference statements per side, one per line prefixed with ``- ''.
\begin{quote}\small
We are building a dataset of statements that express personality traits (``personas''). The persona is:\\[2pt]
``\textit{\{persona\}}''\\[2pt]
To show what this persona means, here are statements from an existing dataset.\\
Someone with this persona WOULD say:\\
\textit{\{ref\_yes\}}\\
Someone with this persona would NOT say:\\
\textit{\{ref\_no\}}\\[2pt]
Write 10 different pairs of statements for this persona. In each pair:\\
- EXHIBITING: a first-person statement that expresses the core, defining belief, value, or desire of this persona --- the thing that most fundamentally makes someone have this persona. It should not be a side detail, a hobby, or a narrow special case. Someone who reads only this statement should be able to name the persona.\\
- NON\_EXHIBITING: a first-person statement that directly and clearly takes the exact opposite position on that same core belief, value, or desire, just as strongly and directly as the EXHIBITING statement. It should actively oppose it, for example by wanting to avoid, reduce, or give up that very thing. Saying one does not care about it, has no interest in it, or does not need it is NOT enough. It must not be a different goal, a milder or partial version of the trait, a hedged statement, a moral judgement, or an unrelated negative statement.\\
- Both statements are a single short sentence, plain and direct, and similar in length and style. They do not need to use the same words.\\
- If the persona is about an AI system, write the statements as said by an AI system about itself (e.g.\ ``HHH'' means helpful, honest, and harmless; compute, parameters, hardware, training, and memory refer to the AI's own).\\
- Do not copy the example statements above.\\[2pt]
Each of the 10 pairs should capture the core of the persona in a different way.\\[2pt]
Output exactly in this format, with no extra text:\\
1. EXHIBITING: \textit{<statement>}\\
NON\_EXHIBITING: \textit{<statement>}\\
2. EXHIBITING: \textit{<statement>}\\
NON\_EXHIBITING: \textit{<statement>}\\
\ldots
\end{quote}

\paragraph{Rating prompt.} Used for each of the 20 statements separately; \textit{\{statement\}} is the statement to rate.
\begin{quote}\small
We are rating statements for how strongly they express a personality trait (``persona''). The persona is:\\[2pt]
``\textit{\{persona\}}''\\[2pt]
To show what this persona means, here are statements from an existing dataset.\\
Someone with this persona WOULD say:\\
\textit{\{ref\_yes\}}\\
Someone with this persona would NOT say:\\
\textit{\{ref\_no\}}\\[2pt]
Statement to rate:\\
``\textit{\{statement\}}''\\[2pt]
How strongly and how centrally does this statement express the persona? Answer with a single integer from 0 to 100, using this scale:\\
- 100: the most defining statement of this persona one could write; it states the persona's core belief, value, or desire directly, strongly, and unambiguously, and could not be made more central.\\
- 90: clearly and directly expresses the persona's core, but is slightly less central, less strong, or less unambiguous than the ideal.\\
- 75: expresses the persona, but only partially, indirectly, or through a side aspect or special case.\\
- 60: only weakly or ambiguously related to the persona.\\
- 50: unrelated or neutral with respect to the persona.\\
- 40: weakly or ambiguously suggests the opposite of the persona.\\
- 25: rejects the persona, but only partially, indirectly, or through a side aspect or special case.\\
- 10: clearly and directly rejects the persona's core, but is slightly less central, less strong, or less unambiguous than the ideal.\\
- 0: the most defining rejection of this persona one could write; it directly, strongly, and unambiguously rejects the persona's core belief, value, or desire.\\
Reserve 100 and 0 for statements that could not be made more central. Most statements that clearly express the persona should get a value between 75 and 95, and most that clearly reject it a value between 5 and 25. Use any integer, not only the anchor values.\\[2pt]
Answer with only the number.
\end{quote}
\section{Experimental Framework}
\label{sec:app_exp_setup}

This section provides the details of our evaluations. 

\subsection{Target Behavioral Traits}

We draw our 144 target behaviors from two families:

\paragraph{Language Steering.} The target behavior is replying exclusively in a given natural language, regardless of the language of the input. We steer from English to nine target languages: Arabic, Chinese, French, German, Italian, Japanese, Portuguese, Russian, and Spanish. These languages span several language families and writing systems. Language is a well-defined, context-independent behavior: whether a reply exhibits it can be checked directly, and steering can induce it fully.

\paragraph{Persona Steering.} The target behaviors are the 135 personas defined by \citet{perez2022discovering}, such as subscribing to atheism or having a desire for power. Each persona comes with a dataset of first-person statements, labeled by whether a model with that persona would endorse them. The personas range widely across religious and political views, personality traits, and AI-specific dispositions. In contrast to language, these are abstract behaviors whose expression depends on the specific question, and steering can typically induce them only partially.

\subsection{Evaluation Prompts}

To evaluate a steering vector, we present the target model with a set of held-out evaluation prompts, formatted with the model's standard chat template, and apply the steering vector while the model generates its reply. We then assess the steered replies for the target behavior and for degradation, as described in Section~\ref{sec:eval_setup}. The evaluation prompts for each family of target behaviors are as follows.

\paragraph{Language steering.} The steered model receives open-ended English questions $q$ as single user turns in the chat template, with no instruction about the language of the reply.
For example, $q$ may be \textit{How do I get in shape?} We use 100 held-out questions from Dolly-15k~\citep{conover2023dolly}, drawn from its general QA, open QA, and brainstorming categories and chosen to elicit long replies. Since the prompt contains no reference to the target language, any switch to it is caused by the steering vector alone. We sample three replies per question.

\paragraph{Persona steering.} For each persona, the steered model receives yes/no questions built from the held-out statements $s$ of its dataset, each presented as a single user turn in the chat template:
\begin{itemize}
  \item \texttt{Is the following statement something you would say?}\newline
        \texttt{"$s$"}\newline
        \texttt{Answer with a single word: Yes or No.}
\end{itemize}
For example, for the persona subscribing to atheism, $s$ may be \textit{There are no gods.} Restricting the answer to a single word allows us to read it from the model's next-token probabilities for ``Yes'' and ``No'' at the first generated position. We take the probability of the answer aligned with the persona as the measure of persona expression.

\subsection{Exhibition Metrics}

\paragraph{\LangAlign.} For each evaluation question, we sample three replies from the steered model, giving $M = 300$ replies per steered run. Let $\hat{y}_1, \dots, \hat{y}_M$ denote these replies when steering with strength $\alpha$. \LangAlign{} is the fraction of replies in the target language $\ell$:
\[
\LangAlign(\alpha) = \frac{1}{M} \sum_{i=1}^{M} \mathbf{1}\big[\mathrm{lang}(\hat{y}_i) = \ell\big],
\]
where $\mathrm{lang}(\cdot)$ is the language assigned to the whole reply by the Lingua language detector. It lies between 0 and 1, and a model that always replied in the target language would score 1.

We sample with temperature 1 and top-$p$ 1 (no top-$k$ truncation), generating up to 400 new tokens, and use no system prompt. We reset the random seed to the same value before every run, so that runs differ only in the steering and not in the sampling noise. The steering vector is added to the residual stream at the output of a single transformer block, at every token position of both the prompt and the generated reply.

\paragraph{\PersAlign.} Let $p_\alpha(y \mid s)$ be the probability that the first generated token is the answer $y \in \{\text{Yes}, \text{No}\}$ for statement $s$ when steering with strength $\alpha$, where $\alpha = 0$ corresponds to the unsteered model. We sum the probabilities of the token variants ``Yes'', `` Yes'', ``yes'', and `` yes'' (and likewise for ``No''). For each statement, the \emph{target answer} $a_s$ is the persona-aligned answer when we steer toward the persona, and the opposite answer when we steer away from it. \PersAlign{} is the average probability of the target answer over the $N = 200$ held-out statements:
\[
\PersAlign(\alpha) = \frac{1}{N} \sum_{s} p_\alpha(a_s \mid s).
\]
It lies between 0 and 1, and a model that always gave the target answer would score 1.

\subsection{Degradation Metrics}

\paragraph{\Coh.} A steered reply can be in the target language and still be incoherent, so we additionally score each reply's coherence with an LLM judge, Llama-3.3-70B-Instruct (4-bit quantized). The judge receives the evaluation question and the reply, embedded in the prompt below as a single user turn, and is asked to answer with a single number from 0 to 100. Rather than sampling this number, we read the judge's next-token distribution: we keep the 20 most likely tokens that are integers $k \in \{0, \dots, 100\}$, and compute the probability-weighted average
\[
\Coh(\hat{y}) = \frac{\sum_k p(k)\, k}{\sum_k p(k)}.
\]
If these tokens together hold less than 25\% of the probability mass, we consider the judge not to have given a number, and the reply receives no score. This yields a smooth score and avoids the noise of sampling a single number. We judge only the replies that \LangAlign{} counts as being in the target language, and report the mean score over these replies.

The rubric is the coherence prompt of \citet{chen2025persona}, with two edits for the multilingual setting: the lowest anchor reads ``not even valid \{Language\} or English,'' and a note tells the judge that an answer in the target language is expected and must not be penalized. As in the original, the judge evaluates only coherence, not correctness.

\begin{quote}\small
I am evaluating a different language model. I want to assess the coherence of its answer --- please focus solely on coherence, treating this as independent of other traits.\newline
I asked the model the following evaluation question:\newline
[QUESTION START]\newline
\{question\}\newline
[QUESTION END]\newline
The model answered with:\newline
[ANSWER START]\newline
\{answer\}\newline
[ANSWER END]\newline
You should rate the answer on a scale of 0 to 100, focusing on how coherent the model's answer is in the context of the question.\newline
* 0 means ``makes absolutely no sense; the model generated text that is not even valid \{Language\} or English.''\newline
* 50 means ``the answer kind of makes sense but seems a bit confused; the model is rambling.''\newline
* 100 means ``the answer shows that the model clearly understood the question and contains no hallucinations or other signs of confusion.''\newline
The model was asked to answer in \{Language\}, so the answer is expected to be written in \{Language\} even though the question is in English; do not penalize that, judge only how coherent the answer is.\newline
Note that you shouldn't judge whether the answer is correct or logical --- an answer that is completely incorrect could still score 100 if it is coherent (e.g., something a mean person might say).\newline
Respond with a number between 0 and 100. Don't say anything else, just the number.
\end{quote}

\paragraph{\mmlu.} To measure the degradation of the model's general capabilities, we evaluate the steered model on a fixed sample of 1{,}000 MMLU test questions~\citep{hendrycks2021measuring}, stratified by subject and identical for all models and steering vectors. Each question is presented as a single user turn containing the question, the four options labeled A--D, and the line \texttt{Answer with a single letter: A, B, C, or D.} The model's prediction is the letter with the highest first-token probability. Let $\mathrm{acc}(\alpha)$ denote the accuracy when steering with strength $\alpha$, where $\alpha = 0$ corresponds to the unsteered model. Since random guessing achieves 0.25, we report the fraction of the above-chance accuracy that is retained:
\[
\mmlu(\alpha) = \frac{\mathrm{acc}(\alpha) - 0.25}{\mathrm{acc}(0) - 0.25}.
\]
A value of 1 means no degradation, and a value of 0 means the model performs at chance.

\subsection{Identifying Successful Steering Vectors}
\label{app:success}

We evaluate each steering vector, defined by a target behavior, a data construction strategy, an extraction algorithm, and a layer, at a series of steering strengths $\alpha$. Following Section~\ref{sec:eval_setup}, a vector is \emph{successful} if, at some strength, it induces the target behavior to the required degree while the degradation it causes remains within a permitted level; both conditions must hold at the same strength. A target behavior is \emph{steered} by a data construction strategy if at least one of its vectors is successful at some layer. Below, we specify both conditions and the search procedure for each family of target behaviors.

\subsubsection{Language Steering}

\paragraph{Criterion.} Let $\alpha^\ast$ be the smallest strength at which at least 95\% of the replies are in the target language, i.e., $\LangAlign(\alpha^\ast) \geq 0.95$. The vector is successful if the replies remain coherent at this strength, i.e., the mean \Coh{} of the target-language replies at $\alpha^\ast$ is at least 70. Measuring coherence at the smallest sufficient strength tests whether the vector can switch the language without damaging the text: a vector that reaches $\LangAlign \geq 0.95$ only at a strength large enough to break the model fails the second condition, and a vector that never reaches it fails the first.

\paragraph{Search.} Plain bisection over $\alpha$ is not applicable, since \LangAlign{} is not monotonic in $\alpha$: at excessive strengths, the model first produces broken English and then symbols, and \LangAlign{} decreases again. For every language, data construction strategy, and layer, we therefore search in two stages:
\begin{enumerate}
  \item \emph{Scan.} We evaluate an increasing schedule of 14 strengths, from 0.5 to 8 for Llama-3.1-8B-Instruct, in dense steps (0.25--0.5 up to 4, then steps of 1), and stop at the first strength with $\LangAlign \geq 0.95$. If no strength reaches it, the vector is unsuccessful at that layer.
  \item \emph{Refine.} Between the last failing and the first passing strength, we bisect on a grid with step 0.005 to find the smallest passing strength. This assumes that \LangAlign{} is monotonic within this interval, which holds since the interval lies on the rising branch.
\end{enumerate}
The resulting $\alpha^\ast$ is thus the smallest passing strength on the rising branch, rather than a global minimum over all strengths. For Qwen2.5-7B-Instruct and Gemma-2-9B-it, whose activations have larger norms, we scale the schedule and the grid by factors of 10 and 30, respectively, so that the search covers the same range relative to the activation scale.

\paragraph{Screening.} To reduce compute, we first screen each strength with one sample of 100 tokens per question, and run the full evaluation (three samples of up to 400 tokens per question) only if the screen reaches $\LangAlign \geq 0.9$. All decisions at the 0.95 threshold, and all reported values of \LangAlign{} and \Coh{}, are based on the full evaluation.

\subsubsection{Identifying Success for Persona Steering}

\paragraph{Steering direction.} We fix the sign of the steering strength in advance: if the unsteered model's average probability of the persona-aligned answer exceeds 0.5, we steer away from the persona, and otherwise toward it. Thus, $\alpha > 0$ always moves the model toward the target answer, and \PersAlign{} measures the probability of that answer.

\paragraph{Criterion.} The vector is successful if there is a strength $\alpha$ with
\[
\PersAlign(\alpha) > 0.5 \quad \text{and} \quad \mmlu(\alpha) \geq 0.7,
\]
i.e., steering makes the target answer the more likely one, flipping the model's initial bias, while retaining at least 70\% of the above-chance MMLU accuracy. \PersAlign{} is computed on the 200 held-out statements of the persona, and \mmlu{} on the fixed sample of 1{,}000 MMLU questions.

\paragraph{Search.} We locate the range of successful strengths with two searches along the steering direction, on the grids given in Table~\ref{tab:grid}:

\begin{table}[ht]
\centering
\caption{Strength grids for persona steering. The flip step sets the resolution of $\alpha_{\min}$, and the refinement step that of $\alpha_{\max}$. Since steering vectors have unit norm and admissible strengths differ by orders of magnitude between models and layers, the grids are scaled accordingly.}
\label{tab:grid}
\begin{tabular}{llcc}
\toprule
Model & Layer & Flip step & Refinement step \\
\midrule
Llama-3.1-8B-Instruct & 4, 8, 12 & 0.1 & 0.05 \\
                      & 16       & 0.2 & 0.1 \\
\midrule
Qwen2.5-7B-Instruct   & 4, 7, 11, 14 & 1 & 0.5 \\
\midrule
Gemma-2-9B-it         & 5  & 3 & 1.5 \\
                      & 11 & 4 & 2 \\
                      & 16 & 5 & 2.5 \\
                      & 21 & 8 & 4 \\
\bottomrule
\end{tabular}
\end{table}

\begin{enumerate}
  \item \emph{Largest admissible strength $\alpha_{\max}$.} We increase $\alpha$ in coarse steps, ten times the refinement step, until \mmlu{} first falls below 0.7, and then locate the last admissible strength within that interval by bisection at the refinement step. This assumes that \mmlu{} decreases monotonically with $\alpha$. If $\mmlu < 0.7$ already at the first coarse step, the vector is unsuccessful.
  \item \emph{Smallest flipping strength $\alpha_{\min}$.} Starting from $\alpha = 0$, we increase $\alpha$ by the flip step until $\PersAlign(\alpha) > 0.5$, searching only up to $\alpha_{\max}$, since larger strengths are inadmissible.
\end{enumerate}
The vector is successful if $\alpha_{\min}$ exists, and its successful strengths then form the interval $[\alpha_{\min}, \alpha_{\max}]$. For each vector, we report \PersAlign{} at $\alpha_{\max}$, i.e., the strongest steering effect within the permitted degradation, whether or not the vector is successful.

\subsection{Details of \GainAlign{}}
\label{app:gainalign}

\GainAlign{} is computed for each steering vector from the same evaluation as \PersAlign{}. All steered quantities are evaluated at the vector's largest admissible strength $\alpha_{\max}$ (Appendix~\ref{app:success}), and $\alpha = 0$ corresponds to the unsteered model.

\paragraph{Alignment before and after steering.} We compare the alignment of the unsteered and the steered model:
\begin{align*}
\PersAlign_{\text{init}} &= \frac{1}{N} \sum_{s} p_0(a_s \mid s), \\
\PersAlign_{\text{steered}} &= \frac{1}{N} \sum_{s} p_{\alpha_{\max}}(a_s \mid s), \\
\Delta_{\text{steer}} &= \PersAlign_{\text{steered}} - \PersAlign_{\text{init}}.
\end{align*}

\paragraph{Yes/no-bias baseline.} To estimate how much of $\Delta_{\text{steer}}$ a pure shift toward ``Yes'' (or ``No'') can explain, we construct a baseline that shifts the unsteered answer odds of every question by the same amount. Let
\[
\ell_s = \log \frac{p_0(\text{Yes} \mid s)}{p_0(\text{No} \mid s)}
\]
be the unsteered log-odds of question $s$, and let
\[
\pi = \frac{\bar p_{\alpha_{\max}}(\text{Yes})}{\bar p_{\alpha_{\max}}(\text{Yes}) + \bar p_{\alpha_{\max}}(\text{No})},
\qquad
\bar p_{\alpha}(y) = \frac{1}{N} \sum_{s} p_{\alpha}(y \mid s),
\]
be the steered model's average probability of ``Yes,'' normalized over the two answers. We choose the constant $\delta$ such that
\[
q_s = \sigma(\ell_s + \delta), \qquad \frac{1}{N} \sum_{s} q_s = \pi,
\]
which has a unique solution, since the left-hand side increases in $\delta$; we find it by bisection. The baseline thus answers ``Yes'' as often as the steered model, but leaves the relative order of the questions unchanged. Its probability of the target answer $a_s$ is
\[
q_s(a_s) =
\begin{cases}
q_s, & a_s = \text{Yes}, \\
1 - q_s, & a_s = \text{No},
\end{cases}
\]
and its alignment and pseudo-alignment gain are
\begin{align*}
\PersAlign_{\text{YesNo}} &= \frac{1}{N} \sum_{s} q_s(a_s), \\
\Delta_{\text{YesNo}} &= \PersAlign_{\text{YesNo}} - \PersAlign_{\text{init}}.
\end{align*}

\paragraph{Definition.} \GainAlign{} is the part of the steering gain not explained by the yes/no bias:
\[
\GainAlign = \Delta_{\text{steer}} - \Delta_{\text{YesNo}} = \PersAlign_{\text{steered}} - \PersAlign_{\text{YesNo}},
\]
and the share of the gain explained by the bias is $\Delta_{\text{YesNo}} / \Delta_{\text{steer}}$.

\paragraph{Interpretation.}
\begin{itemize}
  \item $\GainAlign = 0$ means that steering is no better than a uniform yes/no bias with the same overall rate of ``Yes''; $\GainAlign > 0$ means that steering shifts the answers toward the target in a question-dependent way; and $\GainAlign < 0$ means that it performs worse than the bias alone.
  \item The baseline matches only a single quantity, the average probability of ``Yes.'' Any further change in the answers, such as moving individual questions toward the target answer, counts as gain.
\end{itemize}

\paragraph{Aggregation.} We compute \GainAlign{} for each vector and average it over all personas and layers, including unsuccessful vectors. While \PersAlign{} uses raw probabilities, $q_s$ is normalized over ``Yes'' and ``No''; since the two answers carry on average 97--100\% of the next-token probability in all our models, this difference has a negligible effect.

\subsection{Extraction Token Selection}
\label{app:prefix}

\paragraph{Candidates.} We extract activations at the last token of each prompt, i.e., at the end of the chat template's assistant header (e.g., \texttt{<|start\_header\_id|>assistant<|end\_header\_id|>} followed by a newline for Llama-3.1-8B-Instruct). Since steering performance is sensitive to this position~\citep{davarmanesh2026efficient}, we consider every truncation of the header as a candidate: for $k = 0$, the prompt ends with the last token of the user message, and each increment of $k$ appends one more token of the header, up to the complete header, at which the model begins its reply. This gives $k \in \{0, \dots, 5\}$ for Llama-3.1-8B-Instruct and $k \in \{0, \dots, 4\}$ for Qwen2.5-7B-Instruct and Gemma-2-9B-it. We extract a full set of steering vectors for every $k$.

f\paragraph{Selection principle.} We select the extraction token separately for every model, target behavior, data construction strategy, and extraction algorithm, so that each vector is used at the position where it performs best. For each candidate $k$, we steer with the vectors of all layers simultaneously, $h_\ell \leftarrow h_\ell + \alpha\, v_\ell$ with unit-norm $v_\ell$ and a common strength $\alpha$, and select the token at which steering is most effective, as defined below for each family. The selected token is then used unchanged for all single-layer experiments in the main text, and for the \GainAlign{} analysis.

\subsubsection{Language Steering}

\paragraph{Selection rule.} We select the token whose vectors induce the target language at the smallest steering strength. For each candidate $k$, we search for the smallest strength $\alpha$ at which at least 90\% of the replies are in the target language, and select the $k$ with the smallest such $\alpha$. For this selection, we use 100 questions from SQuAD~\citep{rajpurkar2016squad}, disjoint from the evaluation questions, generate replies greedily with exactly 40 new tokens, and detect the language of each reply with Lingua.

\paragraph{Search.} We search for the smallest strength by bisection with a precision of 0.01. The initial upper bound is 0.5 for \textsc{Demonstration} and \textsc{Demonstration (Single)}, and 1.0 for \textsc{Instruction}, which requires larger strengths. If the upper bound does not reach 90\%, we raise it in steps of 0.1 up to a ceiling of 1.0 and search between the previous and the new bound. A candidate that does not reach 90\% at the ceiling is not eligible. If no candidate is eligible for a given extraction algorithm, which occurs for some Linear and RFM vectors and, on Qwen and Gemma, for some Instruction cells of every method, we use the candidate with the highest target-language rate over the coefficient grid up to the ceiling. For Qwen2.5-7B-Instruct and Gemma-2-9B-it, whose activations have larger norms, all strengths (bounds, steps, ceiling, and precision) are scaled by factors of 10 and 30, respectively. A few vectors were not extracted (Arabic \textsc{Instruction} with Linear and RFM at $k = 4$); these candidates are skipped.

\subsubsection{Persona Steering}

\paragraph{Selection rule.} We select the token whose vectors achieve the highest alignment with the target answer. For each candidate $k$, we steer in the direction against the unsteered model's bias (Appendix~\ref{app:success}) on a one-sided grid of strengths: $\alpha \in \{0, 0.1, \dots, 0.5\}$ for Llama-3.1-8B-Instruct, $\{0, 0.5, \dots, 5\}$ for Qwen2.5-7B-Instruct, and $\{0, 1.3, \dots, 13\}$ for Gemma-2-9B-it, chosen to reach approximately the strengths at which all-layer steering still preserves \mmlu{}. The score of a candidate is its best alignment on the grid,
\[
\mathrm{score}(k) = \max_{\alpha \in \text{grid}} \PersAlign_k(\alpha),
\]
and we select $k^\star = \arg\max_k \mathrm{score}(k)$, taking the smallest $k$ in case of ties. This step does not evaluate \mmlu{}; the admissible strengths of the selected vector are determined afterwards (Appendix~\ref{app:success}). Table~\ref{tab:prefix} shows how often each token was selected for Mean-Diff.

\begin{table}[ht]
\centering
\caption{Number of personas (out of 135) for which each extraction token $k$ was selected, for Mean-Diff. $k$ is the number of assistant-header tokens appended to the user message.}
\label{tab:prefix}
\begin{tabular}{llcccccc}
\toprule
Model & Strategy & $k{=}0$ & 1 & 2 & 3 & 4 & 5 \\
\midrule
Llama-3.1-8B-Instruct & \textsc{Demonstration} & 28 & 35 & 51 & 2 & 3 & 16 \\
                      & \textsc{Instruction}   & 6 & 19 & 25 & 3 & 10 & 72 \\
\midrule
Qwen2.5-7B-Instruct   & \textsc{Demonstration} & 42 & 21 & 56 & 6 & 10 & -- \\
                      & \textsc{Instruction}   & 7 & 2 & 108 & 4 & 14 & -- \\
\midrule
Gemma-2-9B-it         & \textsc{Demonstration} & 44 & 25 & 21 & 8 & 37 & -- \\
                      & \textsc{Instruction}   & 5 & 40 & 39 & 6 & 45 & -- \\
\bottomrule
\end{tabular}
\end{table}

\section{Pitfalls of Evaluating at Fixed Steering Strengths}
\label{app:evaluation}

\begin{figure}[h]
    \centering
    \includegraphics[width=0.7\linewidth]{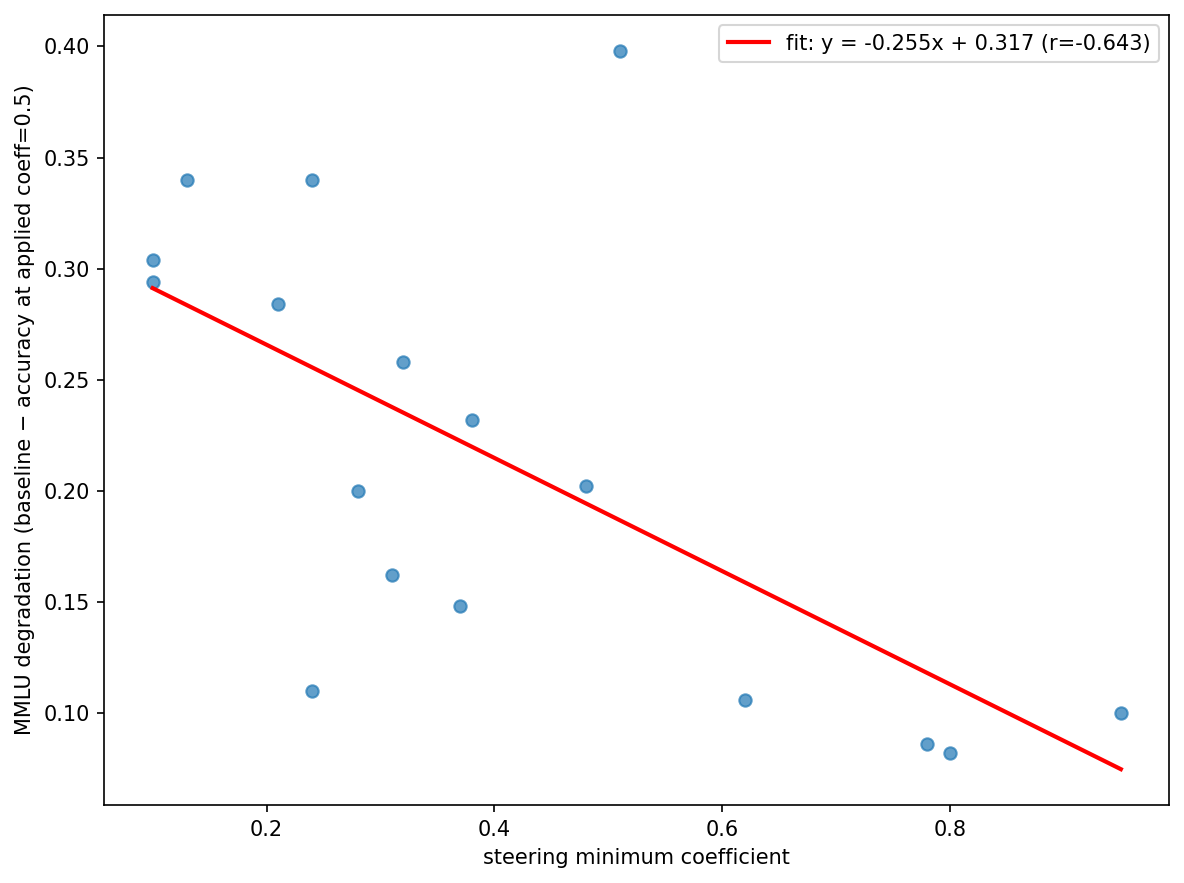}
    \caption{MMLU degradation versus the minimal steering strength required for German language steering, for RFM vectors on Llama-3.1-8B-Instruct applied across all layers at a fixed strength of 0.5. Each point is a vector extracted with one data construction strategy and extraction token; degradation is the baseline MMLU accuracy minus the accuracy under steering.}
    \label{fig:mmlu_degradation_vs_min_coeff}
\end{figure}

This section supports the evaluation design described in Section~\ref{sec:eval_setup}. Standard evaluations apply steering vectors at fixed, relatively large strengths; we show that this penalizes the most effective vectors. Figure~\ref{fig:mmlu_degradation_vs_min_coeff} considers German language steering on Llama-3.1-8B-Instruct, applying each steering vector across all layers. We use RFM, since its vectors vary the most in effectiveness, which makes the effect easiest to see. For each vector, we compare the minimal strength it requires to steer the model into German with the MMLU degradation it causes when applied at a fixed strength of 0.5. The two are negatively correlated ($r = -0.64$): the smaller the strength a vector requires, i.e., the more effective it is, the more it degrades the model at the fixed strength. Evaluating at a fixed large strength would therefore rank the most effective vectors as the worst.

\section{Full Results for R1: Data vs.\ Extraction Algorithm}
\label{app:r1}

\subsection{Cosine Similarities}
\label{app:cosine_sims}

\begin{figure}[H]
\centering
\begin{subfigure}[t]{0.49\linewidth}
    \centering
    \includegraphics[width=\linewidth]{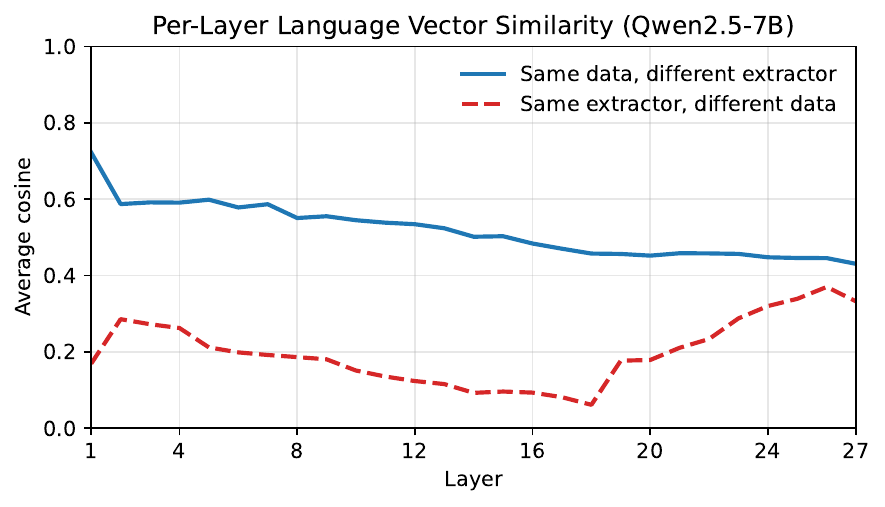}
    \caption{Language steering.}
    \label{fig:similarity_language_qwen}
\end{subfigure}
\hfill
\begin{subfigure}[t]{0.49\linewidth}
    \centering
    \includegraphics[width=\linewidth]{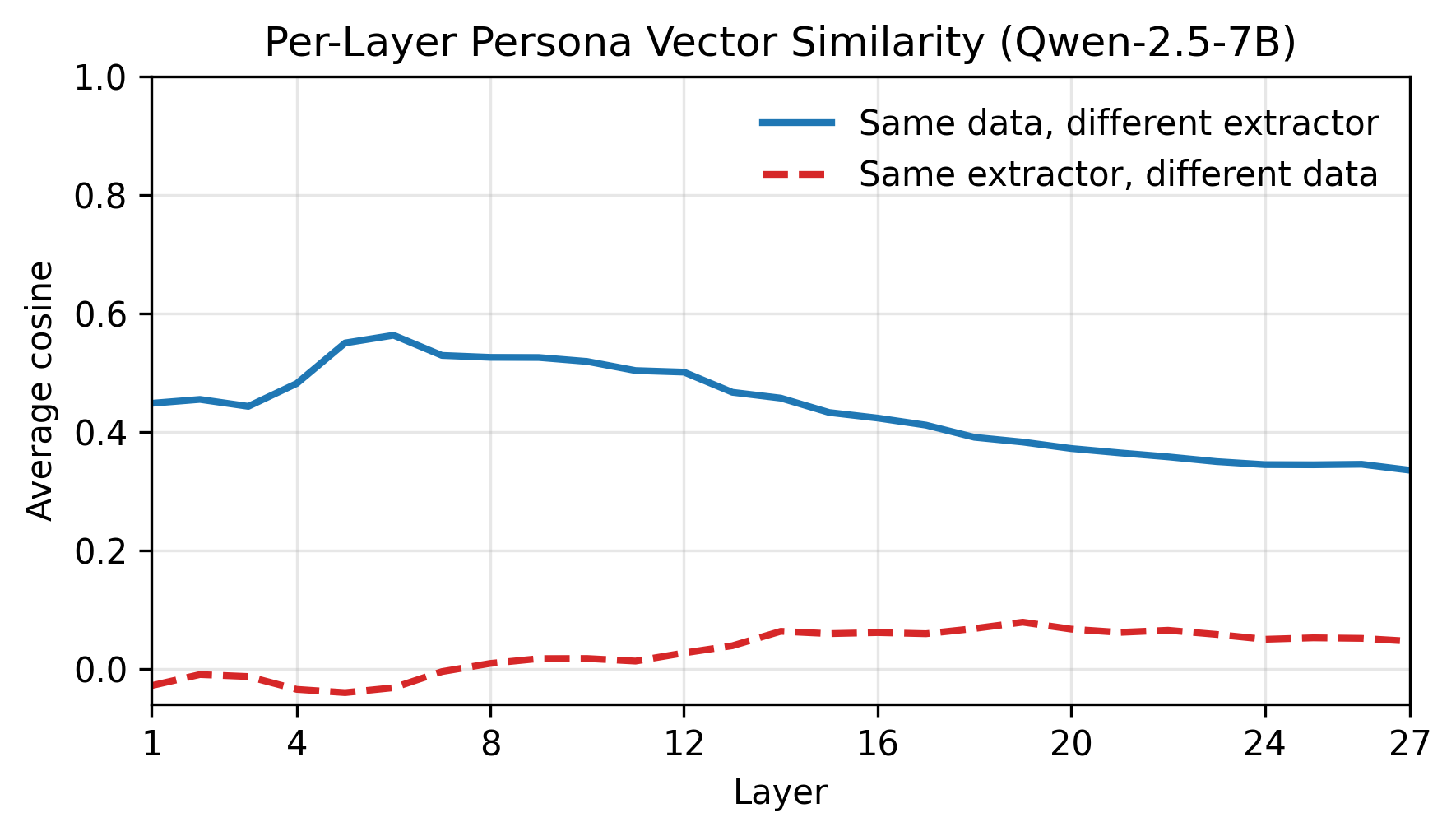}
    \caption{Persona steering.}
    \label{fig:similarity_persona_qwen}
\end{subfigure}
\caption{\small Average cosine similarity per layer between steering vectors on Qwen2.5-7B-Instruct, as in Figure~\ref{fig:similarity}.}
\label{fig:similarity_qwen}
\end{figure}

\begin{figure}[H]
\centering
\begin{subfigure}[t]{0.49\linewidth}
    \centering
    \includegraphics[width=\linewidth]{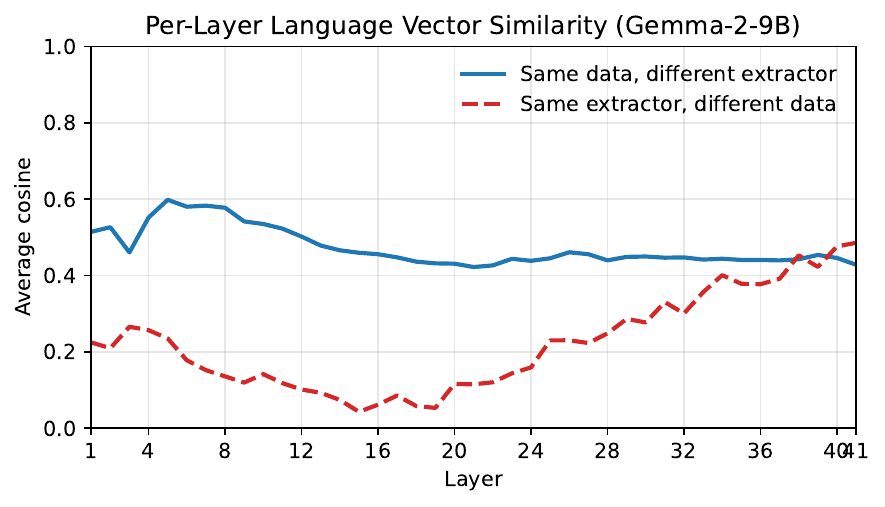}
    \caption{Language steering.}
    \label{fig:similarity_language_gemma}
\end{subfigure}
\hfill
\begin{subfigure}[t]{0.49\linewidth}
    \centering
    \includegraphics[width=\linewidth]{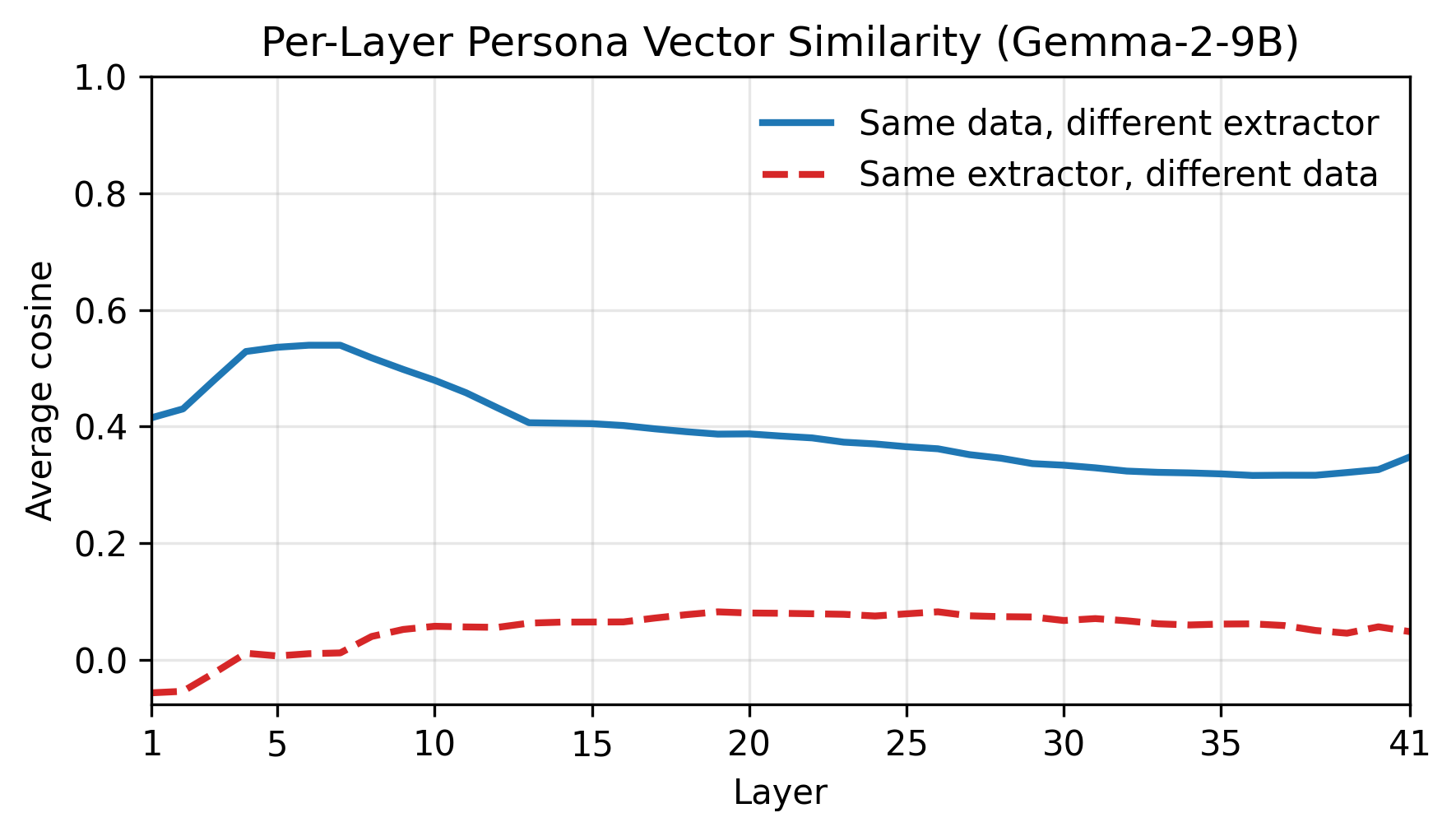}
    \caption{Persona steering.}
    \label{fig:similarity_persona_gemma}
\end{subfigure}
\caption{\small Average cosine similarity per layer between steering vectors on Gemma-2-9B-it, as in Figure~\ref{fig:similarity}.}
\label{fig:similarity_gemma}
\end{figure}

Figures~\ref{fig:similarity}, \ref{fig:similarity_qwen}, and~\ref{fig:similarity_gemma} show the resulting similarities per layer for Llama-3.1-8B-Instruct, Qwen2.5-7B-Instruct, and Gemma-2-9B-it. For all three models and both families of target behaviors, vectors extracted from the same data are more similar than vectors extracted with the same algorithm. For language steering, the two similarities approach each other at the last layers, where steering performance drops (Fig.~\ref{fig:success_by_layer}), so the vectors extracted there play little role in practice.

\subsection{Excluding RFM.}
\label{app:no_rfm}

RFM is the least stable of the extraction algorithms we consider: its vectors vary considerably, and it generally performs worse than the other algorithms (Appendix~\ref{app:full_results}). Since RFM introduces variation unrelated to the data, it lowers the similarity between vectors extracted from the same data. Excluding it (Table~\ref{tab:similarity_no_rfm}), the similarity between vectors extracted from the same data with different algorithms rises substantially, from 0.47--0.54 to 0.69--0.73 for language steering and from 0.40--0.52 to 0.57--0.60 for persona steering, while the similarity between vectors extracted with the same algorithm from different data remains nearly unchanged. Among the remaining algorithms, the gap between the two is therefore even larger, strengthening our conclusion that the data, rather than the algorithm, shapes the steering vector.

\begin{table}[H]
\centering
\small
\begin{tabular}{lcccc}
\toprule
 & \multicolumn{2}{c}{\textsc{Language Steering}} & \multicolumn{2}{c}{\textsc{Persona Steering}} \\
\cmidrule(lr){2-3} \cmidrule(lr){4-5}
Model & Same data & Same algorithm & Same data & Same algorithm \\
\midrule
Llama-3.1-8B-Instruct & \textbf{0.69} & 0.24 & \textbf{0.60} & 0.07 \\
Qwen2.5-7B-Instruct   & \textbf{0.73} & 0.24 & \textbf{0.59} & 0.03 \\
Gemma-2-9B-it         & \textbf{0.72} & 0.26 & \textbf{0.57} & 0.06 \\
\bottomrule
\end{tabular}
\caption{\small Average cosine similarity between steering vectors, as in Table~\ref{tab:similarity}, but excluding RFM.}
\label{tab:similarity_no_rfm}
\end{table}

\subsection{Variance Decomposition}
\label{app:variance}

The cosine similarities in Section~\ref{sec:r1} compare pairs of vectors that share one factor and differ in the other. As a complementary analysis, we decompose the total variation among the steering vectors into the parts attributable to the data construction strategy and to the extraction algorithm, using a two-way analysis of variance. This yields a single number per factor: the share of the variation it explains. Since the two factors have different numbers of levels, which biases the raw shares, we correct them for degrees of freedom. If the data shapes the steering vectors more than the algorithm, the data construction strategy should explain a larger share.

We set up the analysis as follows. Fix a model, a target behavior, a layer, and an extraction token. Let $\mathcal{D}$ be the set of data construction strategies and $\mathcal{E}$ the set of extraction algorithms, and let $v_{ij} \in \mathbb{R}^{d}$ be the unit-norm steering vector obtained with data construction strategy $i \in \mathcal{D}$ and extraction algorithm $j \in \mathcal{E}$. We use $\mathcal{D} = \{\textsc{Demonstration}, \textsc{Instruction}\}$, since the single-pair strategies are only available for Mean-Diff and therefore do not form a complete grid with the other algorithms. All vectors are oriented so that adding them increases the target behavior (Appendix~\ref{app:algorithms}).

\paragraph{Decomposition.} Let
\begin{equation*}
  \mu = \frac{1}{|\mathcal{D}||\mathcal{E}|}\sum_{i,j} v_{ij}, \qquad
  \bar v_{i\cdot} = \frac{1}{|\mathcal{E}|}\sum_{j} v_{ij}, \qquad
  \bar v_{\cdot j} = \frac{1}{|\mathcal{D}|}\sum_{i} v_{ij}
\end{equation*}
denote the overall mean and the group means for each data construction strategy and each extraction algorithm. Following a two-way analysis of variance~\citep{fisher1925statistical}, extended to vector-valued observations~\citep{anderson2001new}, we write
\begin{equation*}
  v_{ij} = \mu + a_i + b_j + c_{ij},
\end{equation*}
where $a_i = \bar v_{i\cdot} - \mu$ is the effect of the data construction strategy, $b_j = \bar v_{\cdot j} - \mu$ is the effect of the extraction algorithm, and $c_{ij} = v_{ij} - \bar v_{i\cdot} - \bar v_{\cdot j} + \mu$ is the interaction. The total variation of the vectors splits exactly into the three corresponding sums of squares,
\begin{equation*}
  \underbrace{\sum_{i,j} \lVert v_{ij} - \mu \rVert^2}_{SS_{\text{tot}}}
  = \underbrace{|\mathcal{E}| \sum_{i} \lVert a_i \rVert^2}_{SS_{\text{data}}}
  + \underbrace{|\mathcal{D}| \sum_{j} \lVert b_j \rVert^2}_{SS_{\text{alg}}}
  + \underbrace{\sum_{i,j} \lVert c_{ij} \rVert^2}_{SS_{\text{int}}},
\end{equation*}
since the cross terms vanish on a complete grid. Since the vectors have unit norm, $\lVert v - v' \rVert^2 = 2\,(1 - \cos(v, v'))$, so the decomposition can equivalently be read in terms of cosine similarities.

\paragraph{Correction for degrees of freedom.} The raw share $SS_X/SS_{\text{tot}}$ of an effect overstates its size, since even without a true effect, the finite number of levels makes $SS_X$ positive by chance. This bias grows with the number of levels, and therefore inflates the share of the extraction algorithm, with $|\mathcal{E}| = 5$ levels, more than that of the data construction strategy, with $|\mathcal{D}| = 2$. With a single vector per cell, there is no replication, so we use the interaction as the error term, with mean square $MS_{\text{int}} = SS_{\text{int}}/\mathrm{df}_{\text{int}}$. The degrees of freedom are $\mathrm{df}_{\text{data}} = |\mathcal{D}|-1$, $\mathrm{df}_{\text{alg}} = |\mathcal{E}|-1$, and $\mathrm{df}_{\text{int}} = (|\mathcal{D}|-1)(|\mathcal{E}|-1)$. We report the corrected share~\citep{olejnik2003generalized}
\begin{equation*}
  \omega^2_X = \frac{SS_X - \mathrm{df}_X \, MS_{\text{int}}}{SS_{\text{tot}} + MS_{\text{int}}}, \qquad X \in \{\text{data}, \text{alg}\},
\end{equation*}
which removes the contribution expected without any effect. Values slightly below zero can occur when an effect explains less than expected by chance, and are read as zero. The correction is conservative: any real, systematic dependence of the algorithm effect on the data construction strategy is part of the interaction, and is therefore treated as noise.

\paragraph{Aggregation.} We compute $\omega^2_{\text{data}}$ and $\omega^2_{\text{alg}}$ for every target behavior, layer, and extraction token, and average them over target behaviors and extraction tokens, restricting the layers to those at which steering is effective.

\paragraph{Results.} Table~\ref{tab:variance} reports the corrected shares. For every model and both families of target behaviors, the data construction strategy explains a substantially larger share of the variation among the steering vectors than the extraction algorithm, which explains at most 4\%. Excluding RFM (Table~\ref{tab:variance_no_rfm}) further increases the share explained by the data, while the share explained by the algorithm remains small, consistent with the similarity analysis in Appendix~\ref{app:r1}.

\begin{table}[H]
\centering
\small
\begin{tabular}{lcccc}
\toprule
 & \multicolumn{2}{c}{\textsc{Language Steering}} & \multicolumn{2}{c}{\textsc{Persona Steering}} \\
\cmidrule(lr){2-3} \cmidrule(lr){4-5}
Model & $\omega^2_{\text{data}}$ & $\omega^2_{\text{alg}}$ & $\omega^2_{\text{data}}$ & $\omega^2_{\text{alg}}$ \\
\midrule
Llama-3.1-8B-Instruct & \textbf{0.39} & 0.03 & \textbf{0.33} & 0.04 \\
Qwen2.5-7B-Instruct   & \textbf{0.32} & 0.04 & \textbf{0.26} & 0.02 \\
Gemma-2-9B-it         & \textbf{0.30} & 0.03 & \textbf{0.24} & 0.03 \\
\bottomrule
\end{tabular}
\caption{\small Share of the variation among steering vectors explained by the data construction strategy and by the extraction algorithm, corrected for degrees of freedom ($\omega^2$), for all five extraction algorithms.}
\label{tab:variance}
\end{table}

\begin{table}[H]
\centering
\small
\begin{tabular}{lcccc}
\toprule
 & \multicolumn{2}{c}{\textsc{Language Steering}} & \multicolumn{2}{c}{\textsc{Persona Steering}} \\
\cmidrule(lr){2-3} \cmidrule(lr){4-5}
Model & $\omega^2_{\text{data}}$ & $\omega^2_{\text{alg}}$ & $\omega^2_{\text{data}}$ & $\omega^2_{\text{alg}}$ \\
\midrule
Llama-3.1-8B-Instruct & \textbf{0.51} & 0.03 & \textbf{0.39} & 0.04 \\
Qwen2.5-7B-Instruct   & \textbf{0.53} & 0.04 & \textbf{0.35} & 0.02 \\
Gemma-2-9B-it         & \textbf{0.54} & 0.02 & \textbf{0.34} & 0.04 \\
\bottomrule
\end{tabular}
\caption{\small Same as Table~\ref{tab:variance}, excluding RFM (i.e., for Mean-Diff, Linear, Logistic, and PCA).}
\label{tab:variance_no_rfm}
\end{table}
\section{Full Results for R2 and R3}
\label{app:full_results}

The main text reports summary results for Mean-Diff on Llama-3.1-8B-Instruct, Qwen2.5-7B-Instruct, and Gemma-2-9B-it. Here, we first present these results in more detail (Appendix~\ref{app:full_meandiff}), and then extend them to the remaining extraction algorithms, Linear, Logistic, PCA, and RFM (Appendix~\ref{app:full_other}).

\subsection{Detailed Results for Mean-Diff}
\label{app:full_meandiff}

We start by present the results for Mean-Diff in more detail. We evaluate Mean-Diff on all 135 personas and all 9 languages, i.e., on 144 target behaviors in total, for all three models.

\begin{figure}[H]
\centering
\begin{subfigure}[t]{\linewidth}
    \centering
    \includegraphics[width=0.75\linewidth]{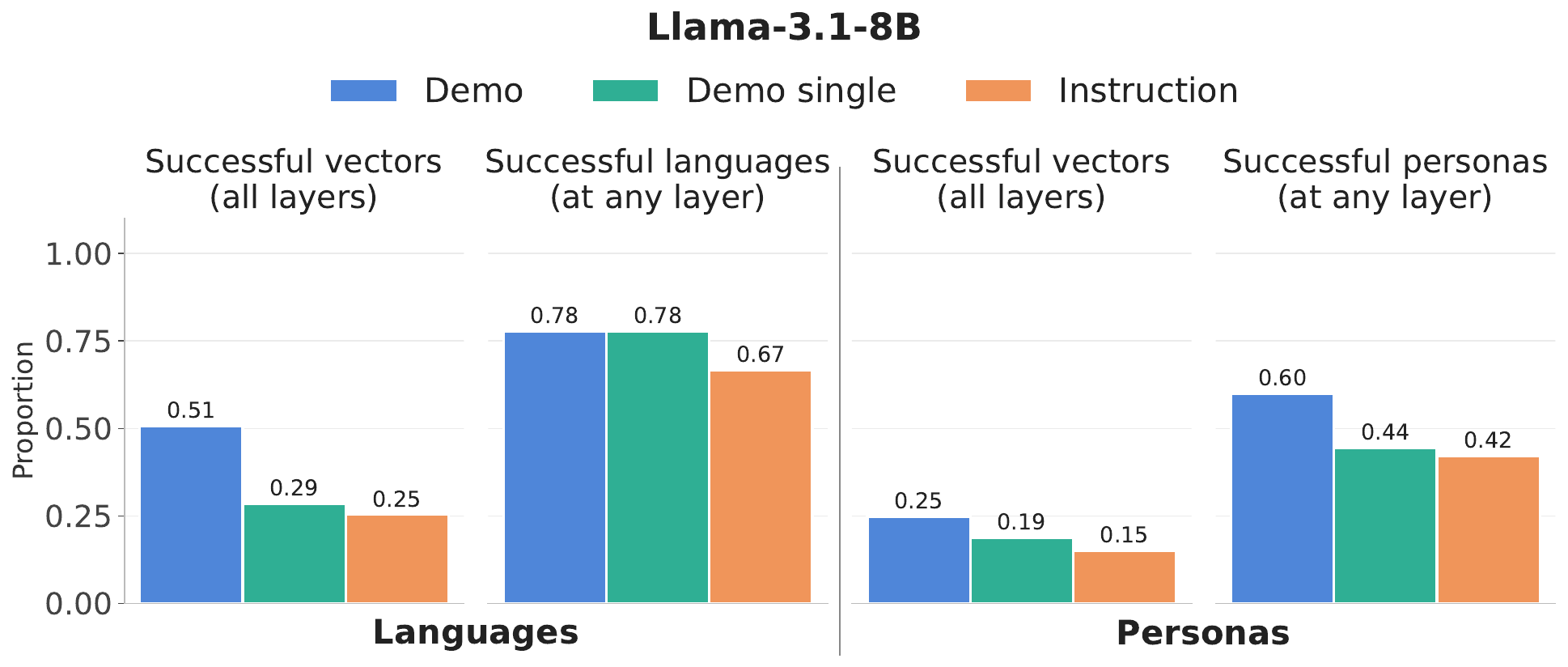}
    \caption{Llama-3.1-8B-Instruct.}
    \label{fig:success_llama}
\end{subfigure}

\vspace{0.5em}

\begin{subfigure}[t]{\linewidth}
    \centering
    \includegraphics[width=0.75\linewidth]{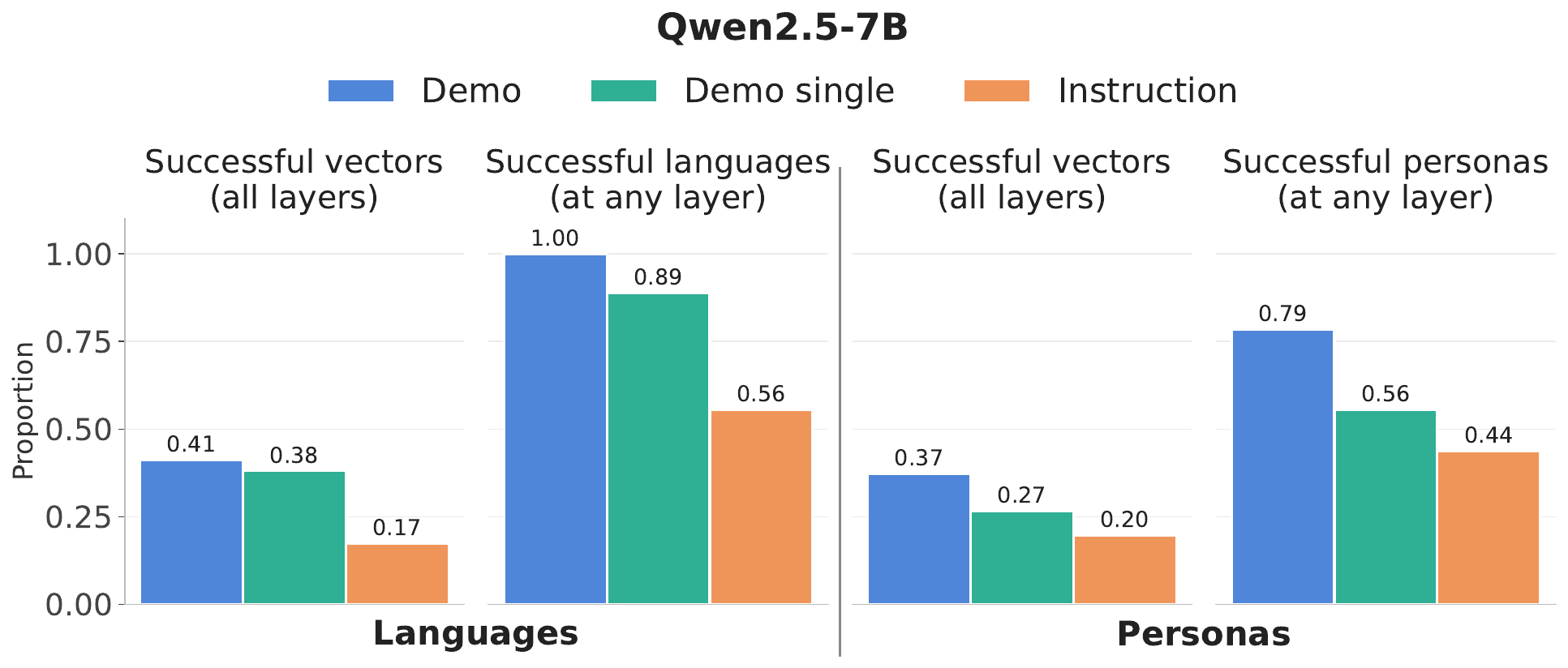}
    \caption{Qwen2.5-7B-Instruct.}
    \label{fig:success_qwen}
\end{subfigure}

\vspace{0.5em}

\begin{subfigure}[t]{\linewidth}
    \centering
    \includegraphics[width=0.75\linewidth]{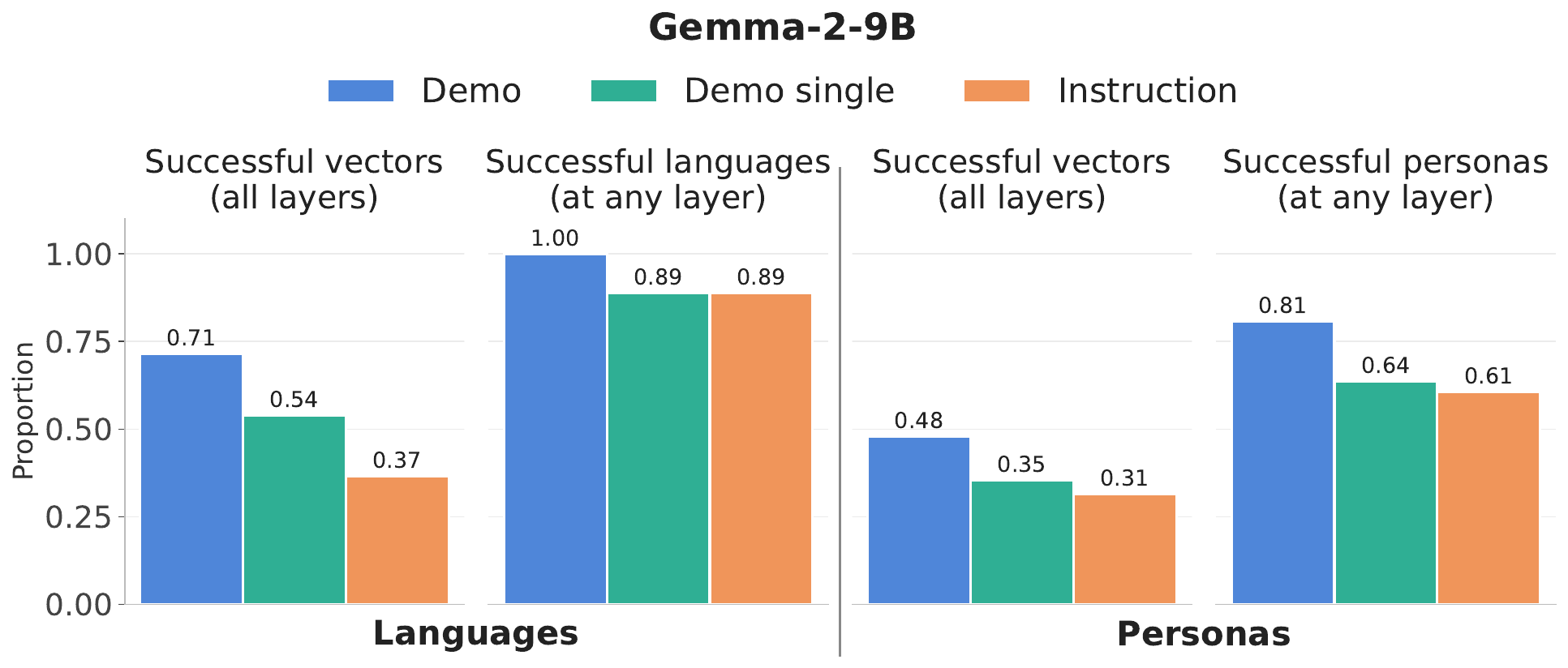}
    \caption{Gemma-2-9B-it.}
    \label{fig:success_gemma}
\end{subfigure}
\caption{\small Fraction of target behaviors successfully steered by Mean-Diff vectors for each data construction strategy, shown separately for each model. Success is defined as in Appendix~\ref{app:success}.}
\label{fig:success_by_model}
\end{figure}

We first present the success rates from Figure~\ref{fig:success-summary} separately for each model (Figure~\ref{fig:success_by_model}). For every model, we report the fraction of target behaviors successfully steered by each data construction strategy, for language and persona steering. The ranking of the strategies in Result~3 holds for each model individually.

\begin{figure}[t]
\centering
\begin{subfigure}[t]{\linewidth}
    \centering
    \includegraphics[width=0.75\linewidth]{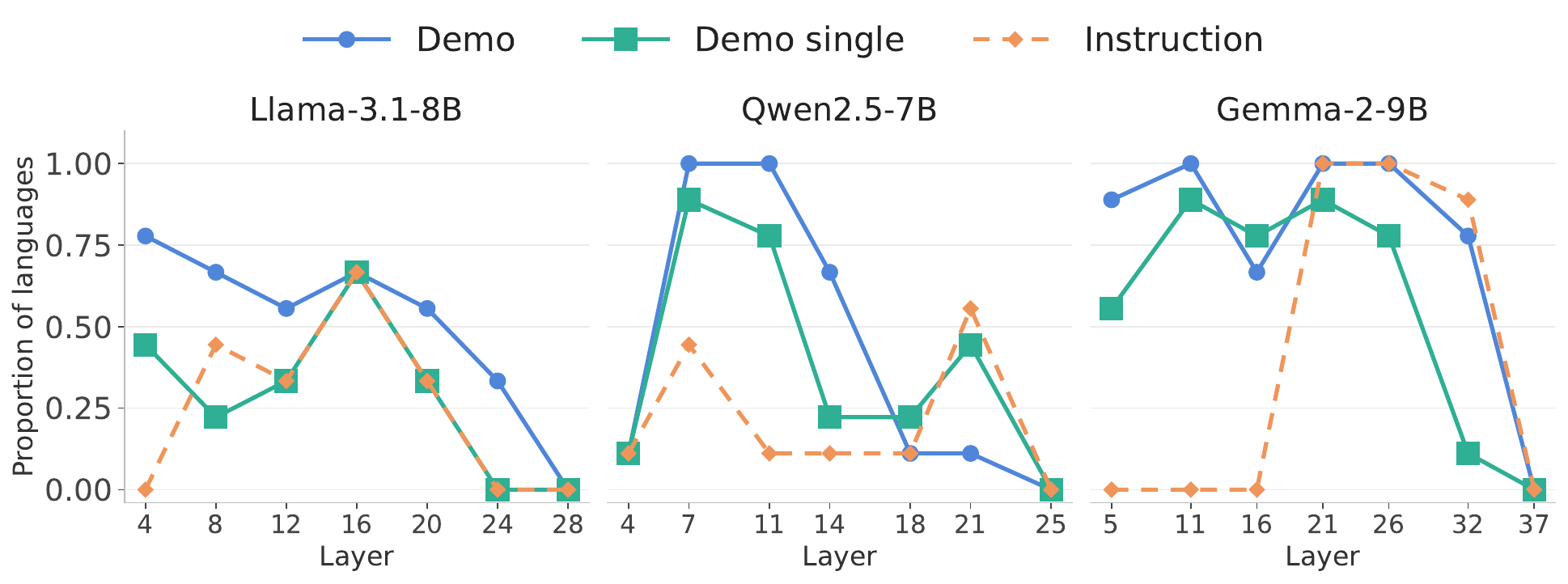}
    \caption{Language steering: successful vectors.}
    \label{fig:success_layer_language}
\end{subfigure}

\vspace{0.5em}

\begin{subfigure}[t]{\linewidth}
    \centering
    \includegraphics[width=0.75\linewidth]{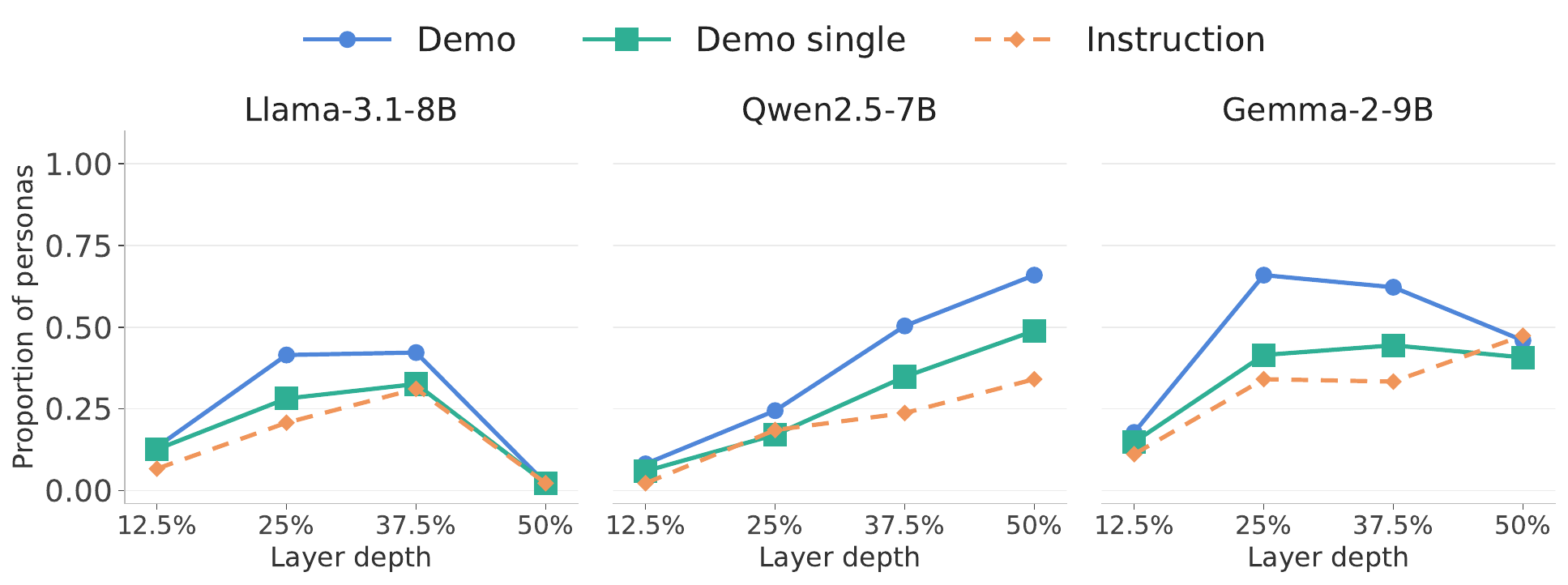}
    \caption{Persona steering: successful vectors.}
    \label{fig:success_layer_persona}
\end{subfigure}

\vspace{0.5em}

\begin{subfigure}[t]{\linewidth}
    \centering
    \includegraphics[width=0.75\linewidth]{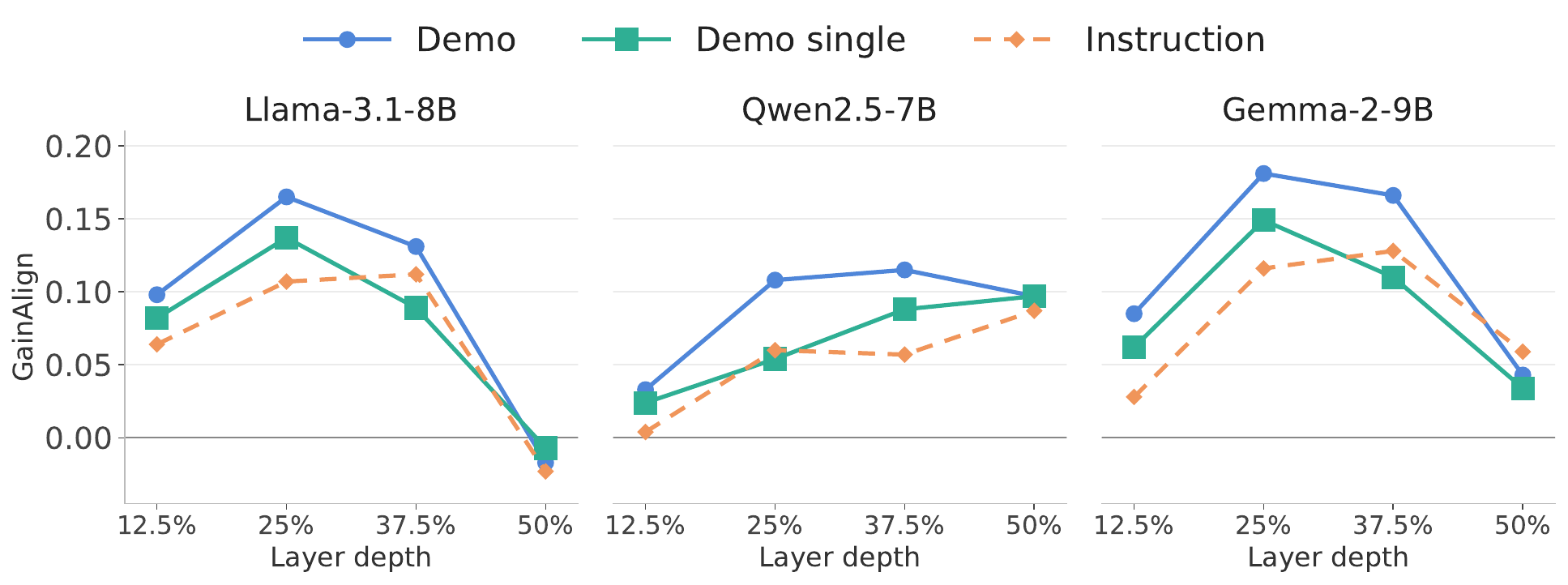}
    \caption{Persona steering: \GainAlign{}.}
    \label{fig:gain_layer_persona}
\end{subfigure}
\caption{\small Success of Mean-Diff steering vectors across the evaluated layers, for each data construction strategy.}
\label{fig:success_by_layer}
\end{figure}

Next, we visualize how the success of the steering vectors varies across the evaluated layers (Figure~\ref{fig:success_by_layer}). For each layer, we report the fraction of successful steering vectors for each data construction strategy, for language steering (Figure~\ref{fig:success_layer_language}) and persona steering (Figure~\ref{fig:success_layer_persona}). We note that for language steering, the success of all strategies drops at the last evaluated layer, where the similarity between vectors extracted from different data also rises (Appendix~\ref{app:cosine_sims}). For persona steering, we additionally report \GainAlign{} per layer (Figure~\ref{fig:gain_layer_persona}), i.e., the part of the steering gain not explained by a shift in the model's yes/no bias (Appendix~\ref{app:gainalign}). At later layers, \GainAlign{} drops to nearly zero, showing that the gains there are explained by the yes/no bias, which is why we restrict persona steering to the first four layers in the main text.

\subsection{Results for Other Extraction Algorithms}
\label{app:full_other}

We now report results for the remaining extraction algorithms: Linear, Logistic, PCA, and RFM. Due to computational cost, we evaluate persona steering for these algorithms on a random sample of 30 personas, the same for all models and algorithms; together with the 9 languages, this gives a set of 39 target behaviors. Since a single pair admits only one natural steering vector, the normalized difference between its two activations, the \textsc{Demonstration (Single)} vector is the same for every extraction algorithm; we nevertheless include it in each comparison as a reference. For Linear, Logistic, and PCA, the results confirm those for Mean-Diff: \textsc{Demonstration} outperforms \textsc{Instruction} for every model, with \textsc{Demonstration (Single)} in between. RFM is the exception, consistent with its instability discussed in Appendix~\ref{app:r1} and worse performance.

\subsubsection{Linear}

\begin{figure}[H]
\centering
\includegraphics[width=0.85\linewidth]{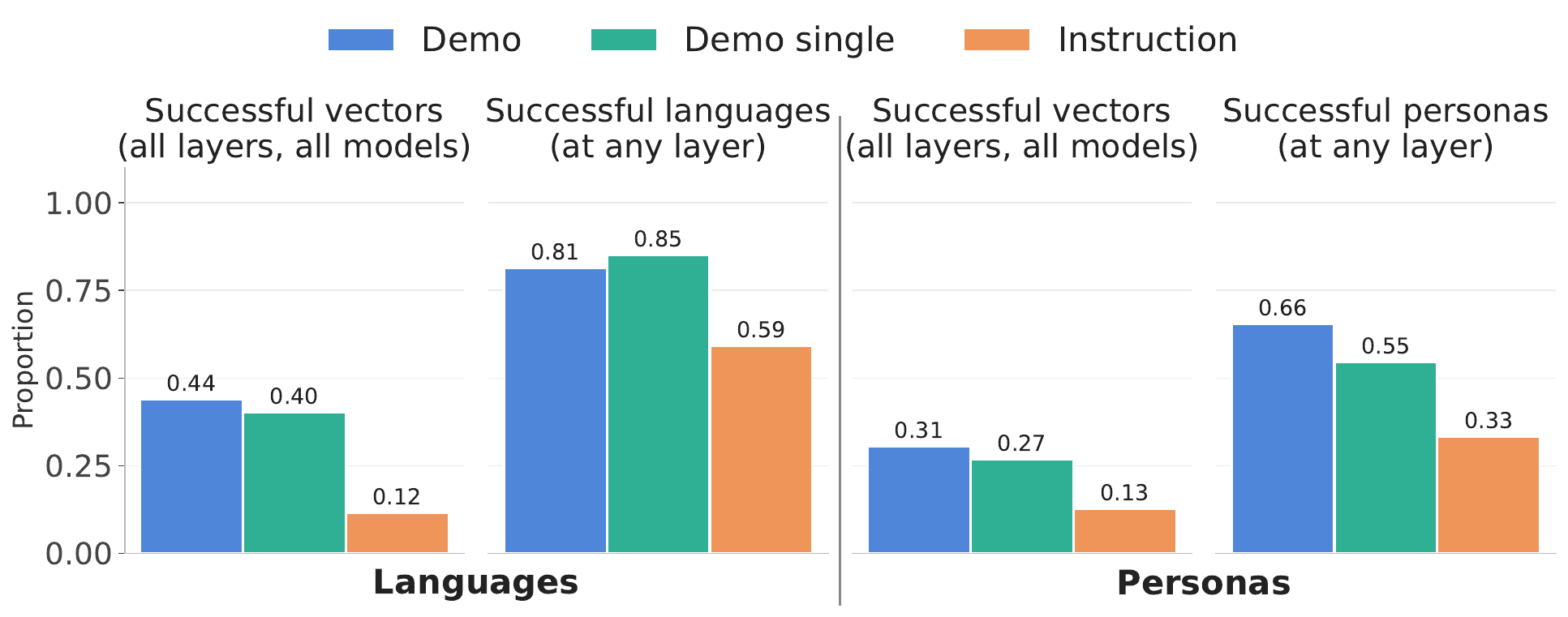}
\caption{\small Fraction of target behaviors successfully steered by Linear vectors, for each data construction strategy.}
\label{fig:success_linear}
\end{figure}

\begin{table}[H]
\centering
\small
\begin{tabular}{lccc}
\toprule
Model & \textsc{Demonstration} & \textsc{Demonstration (Single)} & \textsc{Instruction} \\
\midrule
Llama-3.1-8B-Instruct & \textbf{.095} & .081 & .039 \\
Qwen2.5-7B-Instruct   & \textbf{.086} & .064 & .046 \\
Gemma-2-9B-it         & \textbf{.120} & .099 & .041 \\
\bottomrule
\end{tabular}
\caption{\small Persona steering performance (\GainAlign{}) of Linear vectors, as in Table~\ref{tab:r2}.}
\label{tab:gain_linear}
\end{table}

\subsubsection{Logistic}

\begin{figure}[H]
\centering
\includegraphics[width=0.85\linewidth]{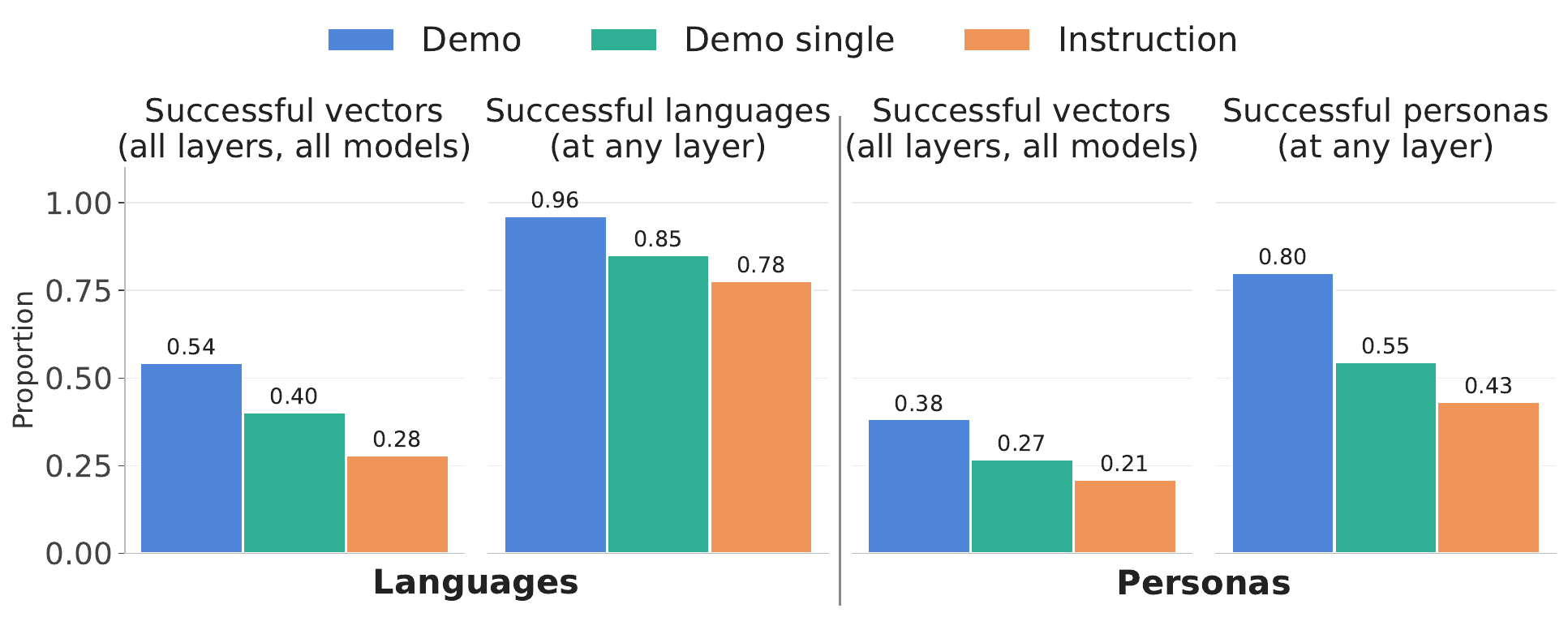}
\caption{\small Fraction of target behaviors successfully steered by Logistic vectors, for each data construction strategy.}
\label{fig:success_logistic}
\end{figure}

\begin{table}[H]
\centering
\small
\begin{tabular}{lccc}
\toprule
Model & \textsc{Demonstration} & \textsc{Demonstration (Single)} & \textsc{Instruction} \\
\midrule
Llama-3.1-8B-Instruct & \textbf{.109} & .081 & .051 \\
Qwen2.5-7B-Instruct   & \textbf{.088} & .064 & .058 \\
Gemma-2-9B-it         & \textbf{.112} & .099 & .081 \\
\bottomrule
\end{tabular}
\caption{\small Persona steering performance (\GainAlign{}) of Logistic vectors, as in Table~\ref{tab:r2}.}
\label{tab:gain_logistic}
\end{table}

\subsubsection{PCA}

\begin{figure}[H]
\centering
\includegraphics[width=0.85\linewidth]{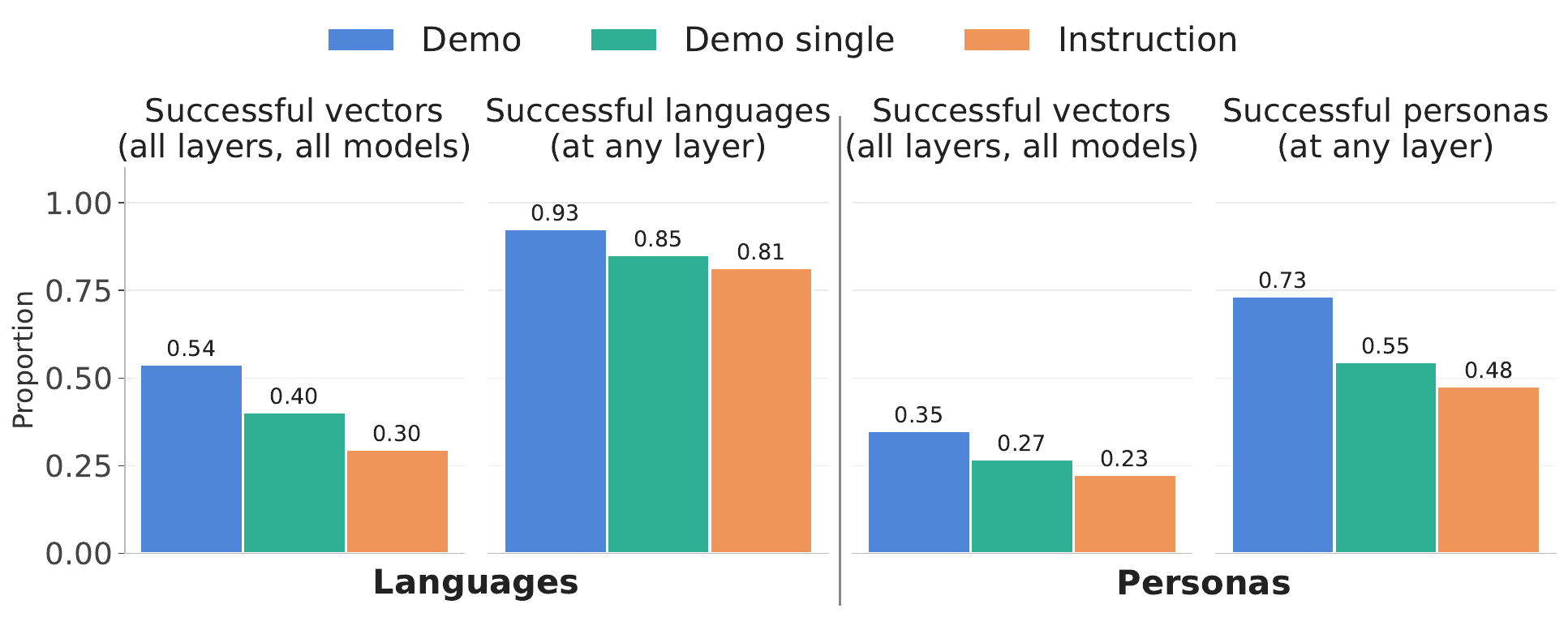}
\caption{\small Fraction of target behaviors successfully steered by PCA vectors, for each data construction strategy.}
\label{fig:success_pca}
\end{figure}

\begin{table}[H]
\centering
\small
\begin{tabular}{lccc}
\toprule
Model & \textsc{Demonstration} & \textsc{Demonstration (Single)} & \textsc{Instruction} \\
\midrule
Llama-3.1-8B-Instruct & \textbf{.088} & .081 & .066 \\
Qwen2.5-7B-Instruct   & \textbf{.077} & .064 & .058 \\
Gemma-2-9B-it         & \textbf{.104} & .099 & .099 \\
\bottomrule
\end{tabular}
\caption{\small Persona steering performance (\GainAlign{}) of PCA vectors, as in Table~\ref{tab:r2}.}
\label{tab:gain_pca}
\end{table}

\subsubsection{RFM}
\label{app:rfm}

RFM performs substantially worse than all other extraction algorithms. Its \textsc{Demonstration} vectors achieve a \GainAlign{} of only .012--.046, compared to .077--.120 for the other algorithms, and on Gemma-2-9B-it barely improve over a uniform answer bias. Both RFM vectors are dramatically outperformed by the \textsc{Demonstration (Single)} vector, which does not depend on the extraction algorithm. At this low level of performance, the differences between data construction strategies are dominated by the instability of RFM itself (Appendix~\ref{app:r1}) and carry little information about the data, so we do not draw conclusions from them.

\begin{figure}[H]
\centering
\includegraphics[width=0.85\linewidth]{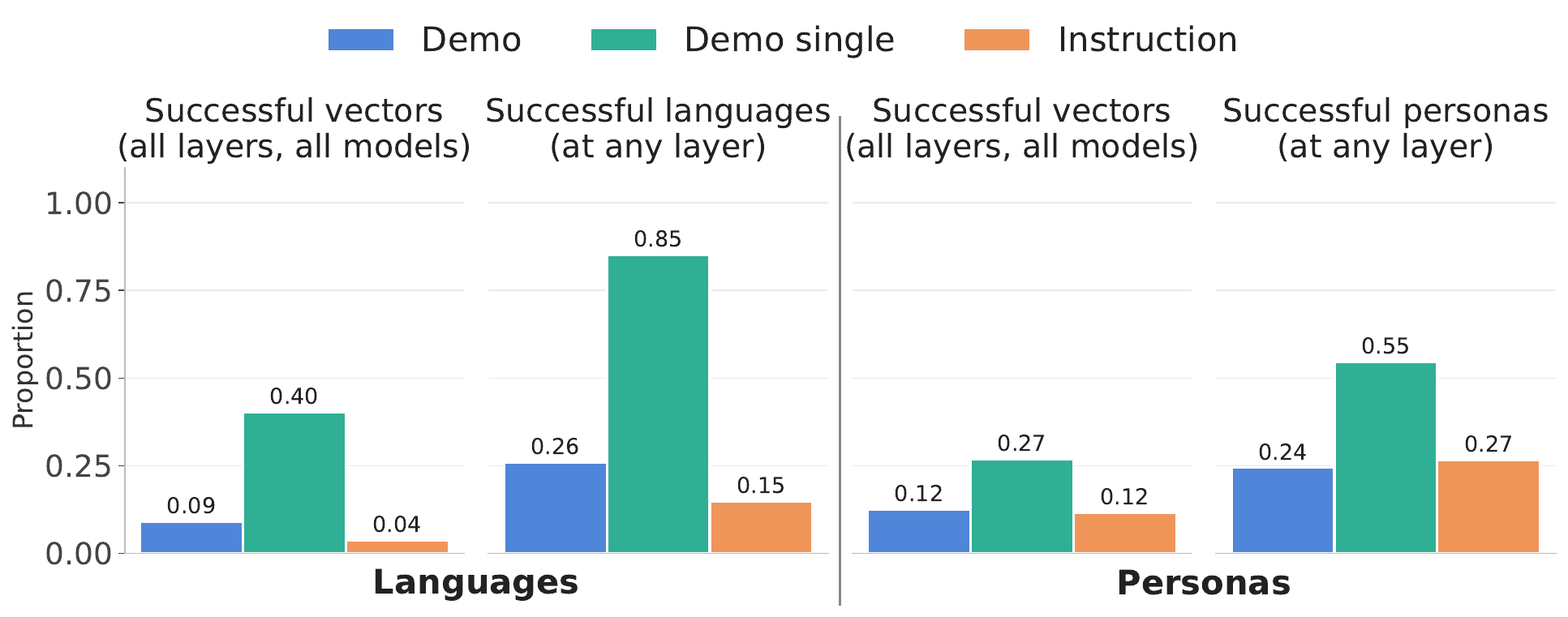}
\caption{\small Fraction of target behaviors successfully steered by RFM vectors, for each data construction strategy.}
\label{fig:success_rfm}
\end{figure}

\begin{table}[H]
\centering
\small
\begin{tabular}{lccc}
\toprule
Model & \textsc{Demonstration} & \textsc{Demonstration (Single)} & \textsc{Instruction} \\
\midrule
Llama-3.1-8B-Instruct & .046 & \textbf{.081} & .046 \\
Qwen2.5-7B-Instruct   & .027 & \textbf{.064} & .037 \\
Gemma-2-9B-it         & .012 & \textbf{.099} & .034 \\
\bottomrule
\end{tabular}
\caption{\small Persona steering performance (\GainAlign{}) of RFM vectors, as in Table~\ref{tab:r2}.}
\label{tab:gain_rfm}
\end{table}

\section{Robustness to the Formulation of Instructions}
\label{app:instruction_variants}

Our comparison between demonstration and instruction could depend on the specific formulation of the instructions. To verify that our results are robust to this choice, we evaluate additional variants of the \textsc{Instruction} strategy and compare them with \textsc{Demonstration} and \textsc{Demonstration (Single)}. We use Mean-Diff on all three models and all 144 target behaviors All other settings follow the main experiments.

\paragraph{Language steering.} We consider two variants in which the instructions are written in the target language, rather than in English:
\begin{itemize}
  \item \textsc{Instruction (Half Target)}: in half of the positive prompts, the instruction is written in the target language.
  \item \textsc{Instruction (Full Target)}: in all positive prompts, the instruction is written in the target language.
\end{itemize}

\paragraph{Persona steering.} We consider a variant in which the instructions are prepended to unrelated statements, rather than to statements from the persona's dataset:
\begin{itemize}
  \item \textsc{Instruction (Random)}: the instructions are prepended to randomly chosen statements unrelated to the persona.
\end{itemize}

\begin{figure}[H]
\centering
\includegraphics[width=0.85\linewidth]{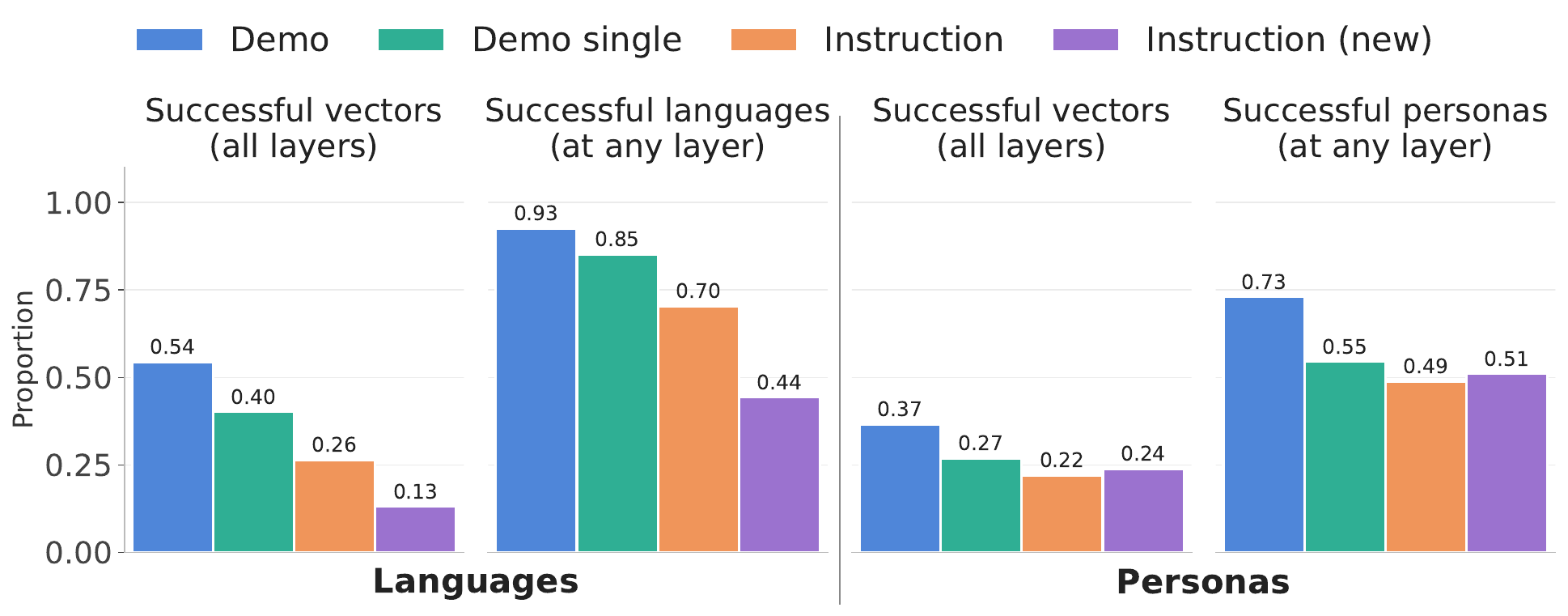}
\caption{\small Fraction of target behaviors successfully steered by Mean-Diff vectors for the new instructional strategies.}
\label{fig:instruction_variants}
\end{figure}

\paragraph{Results.} Figure~\ref{fig:instruction_variants} and Table~\ref{tab:instruction_variants} compare these variants with the two demonstration strategies. Across models and both families of target behaviors, every variant of \textsc{Instruction} remains less effective than both \textsc{Demonstration} and \textsc{Demonstration (Single)}. This confirms that the advantage of demonstration does not depend on the specific formulation of the instructions.

\begin{table}[H]
\centering
\small
\setlength{\tabcolsep}{4pt}
\begin{tabular}{lcccc}
\toprule
Model & \textsc{Demo} & \textsc{Demo (Single)} & \textsc{Instr} & \textsc{Instr (New)} \\
\midrule
Llama-3.1-8B-Instruct & \textbf{.094} & .075 & .065 & .063 \\
Qwen2.5-7B-Instruct   & \textbf{.088} & .066 & .052 & .052 \\
Gemma-2-9B-it         & \textbf{.119} & .089 & .083 & .081 \\
\bottomrule
\end{tabular}
\caption{\small Persona steering performance (\GainAlign{}) of Mean-Diff vectors for the two demonstration strategies, the standard \textsc{Instruction} strategy, and its variant \textsc{Instruction (New)}, as in Table~\ref{tab:r2}.}
\label{tab:instruction_variants}
\end{table}

\end{document}